\documentclass[10pt]{article} 
\usepackage[preprint]{tmlr}
\renewcommand{\headrulewidth}{0pt}
\usepackage{amsmath,amsfonts,bm}

\def\eqref#1{equation~\ref{#1}}

\def\1{\bm{1}}

\DeclareMathAlphabet{\mathsfit}{\encodingdefault}{\sfdefault}{m}{sl}
\SetMathAlphabet{\mathsfit}{bold}{\encodingdefault}{\sfdefault}{bx}{n}

\usepackage{hyperref}
\usepackage{url}
\usepackage{microtype}
\usepackage{graphicx}
\usepackage{booktabs}
\usepackage{tabularx}
\usepackage{longtable}
\usepackage{placeins}
\usepackage{amsmath,amssymb,mathtools,amsthm}
\usepackage{float}
\usepackage{tikz}

\usetikzlibrary{arrows.meta,positioning,fit,calc}
\usepackage[capitalize,noabbrev]{cleveref}

\title{Aligning and Folding: \\ What Networks Do Before They Learn}

\author{\name Jingchuan Xiao \email jingchuan.xiao@mic.ul.ie \\
      \addr Mary Immaculate College
      \AND
      \name Xinyi Sui \email xsui@scu.edu \\
      \addr Santa Clara University
      \AND
      \name Cihan Ruan \email luciacihanruan@gmail.com \\
      \addr Santa Clara University}

\newtheorem{theorem}{Theorem}[section]
\newtheorem{proposition}[theorem]{Proposition}
\newtheorem{lemma}[theorem]{Lemma}
\newtheorem{corollary}[theorem]{Corollary}
\newtheorem{definition}[theorem]{Definition}
\newtheorem{empiricalprinciple}{Empirical Postulate}
\crefname{empiricalprinciple}{Postulate}{Postulates}

\newcommand{\Dalg}{D_{\mathrm{alg}}}
\newcommand{\Dgeo}{D_{\mathrm{geo}}}
\newcommand{\Acal}{\mathcal A}
\newcommand{\Pcal}{\mathcal P}
\newcommand{\Khat}{K}
\DeclareMathOperator{\rank}{rank}

\begin{document}

\maketitle
\begin{abstract}
What can we determine about a neural network before it learns? We propose a
unified framework in which networks are compositions of two fundamental
processes: aligning exposes patterns (makes them linearly readable) on
arbitrary supports in comparable coordinates, and folding combines responses and may discard distinctions.
Convolutional networks, transformers, and state-space mixers arise as special
cases. Our framework rests on two empirical postulates. \emph{Information is
pattern}: a task is generated by finitely many admissible patterns of a
label-independent grammar. \emph{Failure is cost}: once an architecture
jointly exposes these patterns, an exact realization is reachable from some
admissible initialization whenever the declared budgets suffice. We develop
structural criteria for diagnosing irreversible information loss and introduce
a combinatorial capacity of joint pattern exposures, together with an
architecture-based estimator. These quantities enable diagnosis and model
selection before training. Across NAS-Bench-201, NAS-Bench-101, ViT-Lite and
residual blocks, our estimator ranks accuracy more strongly than parameter
count and MACs (Spearman $0.97$ against $0.84$ for parameter count on
ViT-Lite, $0.87$ against $0.22$ on residual blocks, and $0.68$ against $0.44$
on NAS-Bench-101), and more strongly than every training-free proxy on the
cells where it was evaluated. Among residual blocks of identical cost, our
threshold separates the more accurate from the less accurate in 330 of 330
pairs, on both CIFAR-10 and CIFAR-100.
\end{abstract}

\section{Introduction}
\label{sec:intro}

Choosing a convolutional network, a transformer, or a state-space
model---and finding a cheaper variant---often requires costly training and
evaluation. We ask what can be decided beforehand: can an architecture
support a task within a declared learning budget, and which architecture
should be constructed within a declared resource budget? Our approach
examines which input patterns an architecture can expose jointly, and at
what cost. A pattern is exposed at a stage when it is a linear combination of
the responses available there.

Consider two networks with identical parameter counts, computation, depth, and even
the same freedom to construct joint responses. They differ only in which pairs
of input coordinates they bring together. One can solve the task exactly. The
other cannot, whatever its weights. Conversely, two networks of identical cost
can differ substantially in the freedom they have to construct joint
responses. Both cases appear in \cref{sec:experiments}.

We start from two empirical postulates. \emph{Information is pattern}
(EP1): a
task is determined by finitely many patterns of the input, and a pattern may
draw on any set of input sites, however distant. \emph{Failure is cost} (EP2): once
an architecture exposes those patterns jointly, training can reach an exact
realization whenever the declared learning resources suffice. The first
fixes what a task needs; the second connects exposing it to learning. Both
are postulates; for each we suggest a way to falsify it.

We describe architectures using two recurring roles. An \emph{align}
exposes pattern instances in comparable coordinates; a \emph{fold} combines
responses and may discard distinctions among its inputs. Their directed
composition defines an open architecture class. Convolutions, attention,
residual blocks, and state-space mixers are particular programs in this
class, with their usual implementation costs, parameters and
multiply--accumulate operations (MACs). A new architecture combines
existing primitives; a new primitive extends the dictionary.

Within this class, a ledger read from the architecture alone counts the ways
a construction can transform the basis of the patterns it jointly exposes.
Each fold contributes a few local choices: a learnable linear fold chooses
which directions of its inputs to form, and a nonlinearity chooses which of
its responses are on and which are off across positions. The exposures that a stage
can form span a space of finite dimension, a direct sum over their dimensions;
the counts of successive stages multiply along a branching tree, and the
capacity is the dimension of the space obtained in this way. Cover's function-counting theorem
\citep{cover1965} follows as a corollary, the case of a single response map
(Corollary~\ref{cor:cover}).
Accounting for structural dependencies and treating the
remaining choices as independent gives an estimate $\widehat C$ of the capacity and its logarithm $L$, which complement the familiar
implementation costs.

These pieces answer the two questions. \emph{Can an architecture support
a task?} By EP2, it can once it jointly exposes the task's
patterns and the declared budgets suffice; when those patterns are known, an explicit realization certifies
this, and a collision that holds for every weight rules it out.
\emph{Which architecture should be built?} When the patterns are unknown,
$L$ calibrated on a reference screens a declared family, and cost orders the
candidates that pass. Both answers come from the construction
alone: no candidate is instantiated, run forward, or trained before it is
chosen; training only tests the choice. Over the whole NAS-Bench-201 and
NAS-Bench-101 spaces, $L$ ranks accuracy more strongly than parameter count
and outperforms every evaluated training-free proxy on its comparison set. The experiments test each link: exact
certificates on enumerable tasks and natural images, an attempt to falsify
EP2, fourteen residual blocks in two matched-cost groups separated by the
ledger, and admitted sets of residual blocks, benchmark cells and
vision-transformer subnets that average higher accuracy than the excluded ones.

\paragraph{Relation to existing approaches.}
Nuisance quotients and equivariant architectures
\citep{soatto2014,mallat2012,bruna2013,cohen2016,bronstein2021} organize
representations around prescribed transformations; unified accounts
\citep{yu2022metaformer,dao2024ssd,gavranovic2024categorical} describe many
families by one template or algebra. Here task patterns and
their composition determine the structural target; group quotients enter
as a subclass of folds. Linear-region counts \citep{montufar2014} describe
piecewise-linear expressivity. Our count is read from the architecture
before any weight is fixed: it records the directions each learnable fold can
choose and the ways each nonlinearity can then switch its responses on and
off; for a single
map this count recovers Cover's function-counting theorem \citep{cover1965}.
Zero-cost proxies such as NASWOT, SynFlow, Zen, TE-NAS, and NASGraph
\citep{mellor2021naswot,tanaka2020synflow,lin2021zen,chen2021tenas,huang2024nasgraph}
score candidates from initialized networks or graph surrogates, and supernet search trains a shared network
over the whole space \citep{chen2021autoformer}. Our framework
describes these families in one class and, from the architecture alone,
supports both diagnosis and selection without training any candidate
(\cref{app:related}).

\section{Two Empirical Postulates}
\label{sec:principles}

We take two empirical postulates as the foundation of the framework and
develop their implications for network structure, learning, and architecture
selection; the experiments test these implications.

Let $X$ be the task domain of complete inputs and $y:X\to\mathcal Y$ the
target. An input or intermediate field is $A:U\to\mathbb R^c$ on a finite
set of sites $U$. A pattern consists of a support $S\subseteq U$ and a
response rule $\psi:(\mathbb R^c)^S\to\mathbb R$, a real-valued function of
the field on $S$. Supports can be
disconnected or span the whole field. A declared grammar $\Pcal$ specifies
the primitives, support choices, wiring, and readouts independently of the
target labels. Supports and coefficients can subsequently be learned.

\begin{empiricalprinciple}[Information is pattern]
\label{princ:pattern}
The task is determined on $X$ by a finite joint tuple of admissible responses:
\[
 p_i(x)=\psi_i(x|_{S_i}),\qquad p(x)=(p_1(x),\ldots,p_m(x)),
 \qquad y(x)=r(p(x)).
\]
The response rules and readout belong to some label-independent grammar
$\Pcal$, declared before labels are inspected. The readout family consists of affine maps followed by a threshold
or argmax, specified before labels are inspected.
\end{empiricalprinciple}

Thus the relevant information is the collection of responses needed to
decide the task. The tuple need not reconstruct the input. Its responses
must be available in one network at once; having each in a different
network is not enough. A large-support response can
be formed directly or through intermediate responses on smaller supports;
the postulate does not prescribe that decomposition.

\paragraph{Architectures as pattern programs.}
\label{sec:core}
\begin{definition}[Align--fold program]
\label{def:qf}
An align $Q$ exposes pattern instances in shared coordinates. A fold $F$
combines responses and discards selected distinctions on its declared
reachable domain, possibly none. A $QF$ program is a finite, well-typed
directed acyclic composition of stages
\[
 A_{\ell+1}(x)=F_\ell(Q_\ell A_\ell(x))
\]
and declared wiring operations, including branching, concatenation, and
addition.
\end{definition}

An align acts on a bank $QA=(q_v(A))_v$, where $v$ need not be a spatial
translation. Support extraction uses $q_v(A)=A|_{S_v}$. For a convolution,
this is patch extraction and placement; the filter bank then produces
responses, with the layer's own weights, by linear folding across the
extracted coordinates. For a patch
operator $P_v$, weights $W$, bias $b$, activation $\rho$, and aggregation
operator $\operatorname{Agg}$ over the window $V_u$,
\begin{align}
 e_A(v)&=P_vA,&s_A(v)&=We_A(v)+b,\nonumber\\
 r_A(v)&=\rho(s_A(v)),&A'(u,j)&=\operatorname{Agg}_{v\in V_u}r_A(v,j).
 \label{eq:stage}
\end{align}
Thus a $3\times3$ convolution followed by ReLU is $F_\rho\circ F_W\circ
Q_{3\times3}$, with $\operatorname{Agg}$ the identity, and a residual block with
an identity shortcut, inference-time batch normalization absorbed into each
$F_{W_i}$, is
$x\mapsto F_\rho\bigl(F_{\rm add}(x,\,F_{W_2}\circ Q_{3\times3}\circ
F_\rho\circ F_{W_1}\circ Q_{3\times3}(x))\bigr)$.
An align can discard inputs, and a fold can be injective on the reachable
domain.

\begin{definition}[Exposed pattern]
\label{def:exposed}
At a given stage, composing all preceding operations yields effective
patterns on the original input domain. A pattern is \emph{exposed} at that
stage when it lies in the linear span of these effective patterns and the
constant function $1$.
\end{definition}

\paragraph{Response provenance and span.}
Each symbolic response retains its original-input support $S_{\rm orig}$.
Composition propagates the union of incoming supports, including control
dependencies. With a fixed input metric, a response is \emph{full-span}
when $\operatorname{diam}(S_{\rm orig})=\operatorname{diam}(U)$.
Widths, support choices, and the readout are declared with the candidate
family. Local implementations must accumulate enough communication radius
to reach a required distant input (Proposition~\ref{prop:locality}).

The dictionary is open. Adding a primitive can reduce the serial cost of a
construction; finite affine--ReLU expressions also approximate continuous
responses uniformly on compact domains. The exact/approximate distinction,
dictionary-relative depth, and symmetry folds are developed in
\cref{sec:generate,sec:depth,app:foldmechanisms}. They explain how the class
extends without changing the two empirical postulates.

\paragraph{Joint coverage.}
An architecture's formal
combination space records which response rules, supports,
and shared branches can be assembled in one construction. We say that it
\emph{covers a task-generating tuple} when one admissible configuration
exposes all patterns of the tuple at one stage, with the declared readout
of EP\ref{princ:pattern}. Coverage respects the declared grammar, including which parts can coexist
and which weights are shared; having enough output slots of the right shape
is not enough.

For an architecture $E$, fix a protocol $\Pi$ and a declared finite set $\mathcal I_E$ of seeds, each
fixing all randomness of a run, independently of solution weights. Let
$\Dalg(E)$ be the algebraic depth of $E$, its number of linear folds
between input and output, learnable or fixed, taken as the mean over the
tensors entering wherever tensors are combined, weighted by their widths
(Definition~\ref{def:depth}). We observe that algebraic depth is closely related to
accuracy (\cref{tab:depth101}). Let
$S_\Pi(E)$, $M_\Pi(E)$ and $N_\Pi(E)$ be independently specified or
calibrated sample, training-computation and seed-count requirements. The
budgets are $(D_0,S_0,M_0)$ and the number of declared seeds $|\mathcal I_E|$.

\begin{empiricalprinciple}[Failure is cost]
\label{princ:cost}
If the formal combination space of $E$ covers a task-generating joint tuple
and
\[
 \Dalg(E)\le D_0,\qquad S_\Pi(E)\le S_0,\qquad M_\Pi(E)\le M_0,\qquad N_\Pi(E)\le|\mathcal I_E|,
\]
then training under $\Pi$ reaches an exact realization of $y$ on $X$ from some seed in $\mathcal I_E$.
\end{empiricalprinciple}

EP1 fixes what a task needs; EP2 says when training
can reach it. Budgets cannot be defined retrospectively
by whether a run succeeds. Read contrapositively: under joint coverage, if no
admissible initialization reaches an exact realization, some declared budget
is too small; failure is then a matter of cost (EP2). At a fixed finite budget,
achieved accuracy depends jointly on the architecture and the training
protocol; natural-task experiments report this performance relative to
declared references.

\paragraph{Illustrative falsification protocols.}
We give illustrative protocols for falsifying each postulate; they are by no
means the only possible tests.
A declared grammar under which no admissible finite tuple and readout
generate $y$ is insufficient for that task; EP1 itself fails only if no
label-independent grammar generates it. EP2 is testable only once its
budgets, the number of seeds included, are declared before the runs; we
suggest that certified joint coverage and sufficient predeclared budgets
together with failure from every admissible initialization be taken as a
counterexample. With a finite
declared set this is audited exhaustively. For a distribution
$\mathcal D_I$ over initializations, a practical version fixes a success
floor $p_0$ and $n$ draws: if the success rate is at least $p_0$, all $n$
fail with probability at most $(1-p_0)^n$.
An architecture without coverage is a structural negative control.

\section{Combinatorial Freedom of Joint Pattern Structures}
\label{sec:capacity}

\subsection{What is being counted?}
\label{sec:count}

Coverage depends on the task: it asks whether the patterns a task requires are
among those an architecture exposes jointly. For natural tasks these patterns
are unknown, so we ask a question of the architecture alone: how much freedom
does it have in constructing joint exposures? The greater this freedom, the
more likely it is that the required patterns can be exposed jointly. It is a likelihood, and no
guarantee: the two architectures of \cref{sec:experiments} that differ only in
a zero-parameter gather have the same count, and only one of them covers its
task.

For a fixed realization, the patterns exposed at a stage span a response
space; across realizations, an architecture forms different joint
responses and hence different spaces. Our object is a finite, grammar-based description of
their \emph{construction possibilities}.

\begin{definition}[Joint-pattern capacity]
\label{def:capacity}
The joint-pattern capacity $C_{\le\ell}(E)$ of an architecture $E$ is the
dimension of its space of joint constructions up to stage $\ell$, defined
below. We count the directions formed and where each direction is on and off,
once per direction. Finer distinctions along one direction are not counted
separately. Write
$L_{\le\ell}(E)=\log_2C_{\le\ell}(E)$ and $L(E)=L_{\le\ell_{\rm final}}(E)$.
\end{definition}

\paragraph{Structure of the count.}
A pattern is a function of the original input. At each stage, the responses
received from the preceding stages serve as coordinates in which new patterns
are formed. Each stage $\ell$ thus has its own choice space $\mathbb R^{M_\ell}$; a pattern
enters the count as a direction of this space, and a nonlinearity only decides
whether that direction is on. For a linear fold, the choice space has one
coordinate per input read by a kernel, shared across spatial positions. For a
nonlinear fold acting on a single response map, it has one coordinate per
position, with the shared coefficients determining which combinations of
positions can be on. A joint exposure of the stage is the subspace
spanned by the directions that are on; it is a point of the Grassmannian
$\operatorname{Gr}(M_\ell,m)$, where $m$ is its dimension.

The count is made in the choice space. For a linear fold, fixing the incoming
responses gives a linear map $\Phi$ from choices to patterns. Choices in its
kernel form no nonzero pattern. Whenever $m\le\operatorname{rank}\Phi$, a
general $m$-dimensional subspace meets the kernel only at zero and hence forms
$m$ independent patterns. Such subspaces still span the entire exterior power
under the Pl\"ucker embedding (Lemma~\ref{lem:choice}).

A stage can form a continuum of exposures, and they span a space of finite
dimension. Let $V_{\ell,m}$ be the space spanned by the exposures of dimension
$m$ that stage $\ell$ can form, as points of $\operatorname{Gr}(M_\ell,m)$ in its
Pl\"ucker embedding. Every exposure is a linear combination of finitely many of them. The count
of the stage is the dimension of this span, $\dim V_{\ell,m}$. A nondegenerate linear recombination of the
directions acts on $V_{\ell,m}$ as an isomorphism and leaves this dimension
unchanged; $M_\ell$ enters only through the ambient space. Exposures of the same
dimension are points of the same Grassmannian and are treated alike; those of
different dimensions lie in different Grassmannians, and the stage is the
direct sum $V_\ell=\bigoplus_mV_{\ell,m}$. A stage here is one factor of the
construction: a linear fold, whatever its number of output maps, or one response map
of a nonlinear fold.

What is counted is the joint construction: what the last stage can expose,
together with what the earlier stages formed on the way. A stage forms
its exposures from what it receives, and counting them once for each dimension
of the stage before collects all the possibilities. Alternatives
within a stage therefore add, and the counts of successive stages multiply.
Exposures that are held side by side expose the sum of their subspaces. The
response maps of one layer are retained as separate factors of the joint
construction, and their counts multiply. Branches that are concatenated after a shared interior draw on the
same space $V$; their sum depends on them only as an unordered set of distinct
exposures, so they combine by the wedge product, and $r$ of them are counted
by $\Lambda^rV$, of dimension $\binom{\dim V}{r}$.

Because what a stage can form depends on what it receives, the construction is
a tree. Let $E$ have stages $1,\ldots,n$. For the purpose of counting, exposures
of the same dimension are treated alike: their dimensions and multiplicities
are kept, and their particular positions on the Grassmannian are set aside. A
stage thus passes on the family of dimensions of the exposures it can form, and
what stage $\ell$ forms depends on the dimensions $m_1,\ldots,m_{\ell-1}$
formed before it. Let
$V^{(m_1,\ldots,m_{\ell-1})}_{\ell,m}\subseteq V_{\ell,m}$ be the space spanned
by the exposures of dimension $m$ that stage $\ell$ forms after these. The
count is defined from the last stage back:
\begin{equation}
 C_{n+1}=1,\qquad
 C_\ell(m_1,\ldots,m_{\ell-1})
 =\sum_{m_\ell=0}^{M_\ell}\dim V^{(m_1,\ldots,m_{\ell-1})}_{\ell,m_\ell}\;
   C_{\ell+1}(m_1,\ldots,m_{\ell-1},m_\ell),
 \label{eq:tree}
\end{equation}
and the capacity is $C(E)=C_1$. It is the number of leaves of the tree, in which
each stage branches once for every dimension of the space it spans. The
capacity measures the dimension of the space of joint constructions. Within a
stage, alternatives of different dimensions form a direct sum. Across stages,
the tensor product records successive choices, conditional on what the
preceding stages have formed. Thus
\begin{equation*}
 \mathcal V(E)=\bigoplus_{(m_1,\ldots,m_n)}\;\bigotimes_{\ell=1}^{n}
   V^{(m_1,\ldots,m_{\ell-1})}_{\ell,m_\ell},
 \qquad C(E)=\dim\mathcal V(E).
\end{equation*}
Distinct constructions may lead to the same final exposure. Within a given
architectural family, we assume that greater freedom in joint construction
generally translates into greater freedom in joint pattern exposure. The local
geometric results in Lemmas~\ref{lem:choice} and~\ref{lem:relu-span} motivate this assumption.

\begin{proposition}[Composition of joint-pattern capacities]
\label{prop:count}
With the notation of \cref{eq:tree},
\[
 C(E)=\sum_{(m_1,\ldots,m_n)}\;\prod_{\ell=1}^{n}\dim V^{(m_1,\ldots,m_{\ell-1})}_{\ell,m_\ell}.
\]
If $V^{(m_1,\ldots,m_{\ell-1})}_{\ell,m}=V_{\ell,m}$ for all $\ell$, $m$ and
$m_1,\ldots,m_{\ell-1}$, then $C(E)=\prod_{\ell=1}^{n}\dim V_\ell$.
\end{proposition}

\begin{proof}
Dimensions add under direct sums and multiply under tensor products. When the
stage spaces are independent of the preceding dimensions, the sum factorizes.
\end{proof}

For example, a linear fold choosing two directions from four contributes
$\binom42=6$ dimensions. If the space of continuations has dimension three for
each, the joint construction space has dimension $6\times3=18$.\\
A simple corollary is Cover's function-counting theorem \citep{cover1965}.

\begin{corollary}[Cover, 1965]
\label{cor:cover}
Consider a nonlinear fold that applies ReLU to a single response map. If the
$N$ input vectors received at its positions are in general position in
$\mathbb R^d$, varying the shared coefficients and the bias switches the $N$
positions on and off in
\[
 2\sum_{i=0}^{d}\binom{N-1}{i}
\]
ways. 
\end{corollary}

\subsection{Estimating the capacity}
\label{sec:estimate}

\Cref{sec:count} specifies what is to be measured. We now describe how we
estimate it from the architecture alone. Counting $C$ exactly is difficult because the choices depend on one another
through the structure. A configuration carries its response rules,
original-input supports, shared sources and construction provenance from stage
to stage. Each stage
passes the direct sum of its exposures to the next, which is counted
separately on every summand; the total is formed only at the end. One formal
choice can correspond to continuously many numerical realizations.
Dependencies that the accounting below does not resolve are counted as
independent choices. This can only add choices that are not jointly feasible, so the
factorized estimate is meant as an upper count.

The channel responses are treated as a basis of the exposed pattern space.
The transformations before and after a nonlinearity (usually linear) hand it
the dimensions to be cut in a suitable form and then fetch the result.
Motivated by the general-position intuition of intersection theory, the
ledger treats learnable and nonlinear folds as opportunities to transform the
exposed basis and change its span.

For a fold $F$, let $k_F$ be the number of one-dimensional inputs each of its
kernels reads: $k_F=k_hk_wc_{\rm in}/g$ for a $k_h\times k_w$ convolution with
$g$ groups, and $k_F=d_{\rm in}$ for a dense map. Spatial positions within a
response map are instances of the same response rule on different supports;
a kernel is shared across them and is counted once.

\emph{Learnable linear folds choose directions.} A fold with $n_F$ output maps
chooses $\min(k_F,n_F)$ of the $k_F$ input directions its kernels read, that
is, one of the $\binom{k_F}{\min(k_F,n_F)}$ coordinate points of
$\operatorname{Gr}(k_F,\min(k_F,n_F))$. The minimum appears because a fold
cannot choose more directions than it receives. These coordinate points are a
basis of the space spanned by all the subspaces that the kernels can form, so
the count is the dimension of that space. The kernels are unordered, so
the fold contributes
\[
 \ell_F=B(k_F,n_F),\qquad B(k,n):=\log_2\binom{k}{\min(k,n)},
\]
which is $0$ when $n_F\ge k_F$. A composition of linear maps is linear.
Learnable linear folds applied in succession with no nonlinearity between
them, each intermediate output feeding only the next fold, are therefore one
fold whose kernel reads the union of their offsets: two $3\times3$
convolutions on $c$ maps read $k_F=25c$.

\emph{Nonlinear folds choose where to cut.} A ReLU, or a nonlinearity like it,
is a nonlinear fold. We call a nonlinear fold a \emph{cut} for short, and use
the two terms interchangeably. A direction formed by a fold is
read at every position of its map, and each reading is a direction of the
choice space of the cut; the cut switches each of them on or off. On a map of $N$
positions the cut receives at each position a linear function of the
coefficients that reach it. When $d$ coefficients reach it for the first time,
its pre-activations over the $N$ positions range over a linear subspace of
dimension at most $d+1$, the bias included. Let $\nu(N,d)$ be the number of
ways in which such a map can be cut, that is, of assignments of on and off to
its positions.

The same principle applies within each choice of a ReLU. Fixing which positions
are on and off restricts the coefficients to a region on which the fold acts
linearly. Whenever the assignment is strictly realizable, this region is open,
and its responses span the full image of the corresponding linear map
(Lemma~\ref{lem:relu-span}).

To count them, fix what the map receives, take its positions in general
position, and add them one at a time, as the tree of \cref{sec:count} adds
stages. A way of cutting the first $N-1$ positions either determines the state
of the $N$-th position or leaves both states possible. It leaves both exactly
when the kernel can be chosen to vanish at the $N$-th position, which uses up
one coefficient, so these ways are as numerous as the ways of cutting $N-1$
positions reached by $d-1$ coefficients. Hence
\[
 \nu(N,d)=\nu(N-1,d)+\nu(N-1,d-1),\quad\nu(1,d)=\nu(N,0)=2,
 \qquad\text{so that}\qquad
 \nu(N,d)=2\sum_{i=0}^{d}\binom{N-1}{i}.
\]
Cover's function-counting theorem \citep{cover1965} gives the same number for
a single map; it is a special case of the construction (Corollary~\ref{cor:cover}).

Each counted map is a stage of its own (\cref{sec:count}) and contributes
$\log_2\nu(N,d)\le N$; the maps of a cut multiply. A cut on
$c$ maps counts at most $\min(c,k_F)$ of them, $k_F$ being the
inputs read by each kernel that feeds it: the linear parts of a cut's
pre-activations span a space of dimension at most $k_F$, and one way of
cutting is counted per basis direction. Within a construction, each direction
is counted once. A cut
is therefore counted once, and a coefficient only at the first cut it reaches;
two ReLUs on the same field, or on fields differing by a positive scale, cut it
in the same ways and are one cut, and a ReLU on a field that is already
nonnegative is the identity and counts $0$. GELU and SiLU, smoothed versions
of ReLU, are cuts like it.

\emph{Fixed folds choose nothing.} The capacity counts the directions formed
and where they are on and off (Definition~\ref{def:capacity}). Normalization,
softmax, sums and concatenation neither form a direction nor switch one, and
contribute $0$. The same holds for every combination of positions within one
map, such as max pooling, attention weights and global pooling: the positions
are instances of one response rule, and combining them forms no new direction.
A fixed linear fold can lose directions, as average pooling does; a lost
direction is not exposed, so it is removed from the cut that would first count
it. A max over branches is a cut, since
$\max(a,b)=b+\operatorname{ReLU}(a-b)$. When a module concatenates $r$ of its branches at its output, as a cell of
NAS-Bench-101 does, they combine by the wedge product (\cref{sec:count}): if
the rest of the module, its interior, has $2^{L_{\rm int}}$ exposures, the
module counts $\log_2\binom{2^{L_{\rm int}}}{r}\simeq rL_{\rm
int}-\log_2r!$.
\Cref{app:dictionary} lists the count of each common primitive and what
follows for shared weights and repeated cuts.

After the declared reductions, let $\mathcal F_{\le\ell}$ be the learnable
linear folds up to stage $\ell$ and $\mathcal R_{\le\ell}$ the cuts, a cut $R$
counting $c_R$ maps of $N_R$ positions reached by $d_R$ new coefficients, and
let $\delta_{\le\ell}(E)$ be the deduction for directions lost in fixed linear
folds. The estimate is
\[
 \widehat C_{\le\ell}(E)=2^{-\delta_{\le\ell}(E)}\prod_{F\in\mathcal F_{\le\ell}}\binom{k_F}{\min(k_F,n_F)}
 \prod_{R\in\mathcal R_{\le\ell}}\nu(N_R,d_R)^{c_R},
\]
\[
 \widehat L_{\le\ell}(E)=\log_2\widehat C_{\le\ell}(E)
 =\sum_{F\in\mathcal F_{\le\ell}}\ell_F+\sum_{R\in\mathcal R_{\le\ell}}c_R\log_2\nu(N_R,d_R)-\delta_{\le\ell}(E).
\]
This is the factorized form of Proposition~\ref{prop:count}: dependencies between stages
that the accounting above does not resolve are counted as independent.
Propagating the consequences of earlier cuts follows directly from the
conditional structure of \cref{eq:tree}. A cut switches positions off, and a
later cut reads nothing at a position where every one of its sources is off in
all maps; the constructions in which this happens are removed
(\cref{app:propagation}). We estimate this effect for sources read at a
single position, as detailed there. From here on, $L$ denotes the estimate
with this propagation. A simplified estimate omitting it changes the Spearman
correlations with accuracy by at most $0.0006$ (\cref{app:propagation}).

Later folds contribute because each transforms the basis that earlier folds
formed. The estimate accumulates along the construction and is computed
without weights or activation samples.

\begin{figure}[h]

\begin{center}
\resizebox{\textwidth}{!}{%
\begin{tikzpicture}[
  font=\sffamily, >={Stealth[length=2mm]},
  lf/.style={draw=green!45!black, fill=green!10, rounded corners=2pt, thick, minimum height=8mm, minimum width=11mm, align=center},
  ct/.style={draw=orange!80!black, fill=orange!18, rounded corners=2pt, thick, minimum height=8mm, minimum width=12mm, align=center},
  fx/.style={draw=black!60, dashed, rounded corners=2pt, thick, minimum height=8mm, minimum width=10mm, align=center},
  ann/.style={font=\rmfamily\small, text=black!75, align=center},
  every path/.style={draw=black!80, thick}]
\node (x) at (0,0) {};
\node[fx, right=6mm of x] (ln1) {LN};
\node[lf, right=9mm of ln1] (wk) {$W_k$};
\node[lf, above=5mm of wk] (wq) {$W_q$};
\node[lf, below=5mm of wk] (wv) {$W_v$};
\node[fx, right=9mm of wk, yshift=6.5mm] (qk) {$q_i\!\cdot\!k_j$};
\node[fx, right=7mm of qk, yshift=-6.5mm, minimum width=24mm] (sm) {softmax, $\sum_j a_{ij}v_j$};
\node[lf, right=7mm of sm] (wo) {$W_o$};
\node[fx, right=7mm of wo, minimum width=8mm] (p1) {$+$};
\node[fx, right=7mm of p1] (ln2) {LN};
\node[lf, right=7mm of ln2] (w1) {$W_1$\\[-1pt]{\scriptsize $d\!\to\! d_{\rm ff}$}};
\node[ct, right=9mm of w1] (ge) {GELU};
\node[lf, right=9mm of ge] (w2) {$W_2$\\[-1pt]{\scriptsize $d_{\rm ff}\!\to\! d$}};
\node[fx, right=7mm of w2, minimum width=8mm] (p2) {$+$};
\node[right=5mm of p2] (out) {out};
\draw (x.center) -- (ln1);
\fill (x.center) ++(3mm,0) circle (1.3pt);
\coordinate (sp) at ($(ln1.east)+(4mm,0)$);
\draw (ln1) -- (sp); \draw[->] (sp) |- (wq); \draw[->] (sp) -- (wk); \draw[->] (sp) |- (wv);
\draw[->] (wq.east) -- ++(4mm,0) |- (qk.west);
\draw[->] (wk.east) -- ++(4mm,0) |- (qk.west);
\draw[->] (qk.east) -| ($(sm.north)+(-6mm,0)$);
\draw[->] (wv.east) -| ($(sm.south)+(-6mm,0)$);
\draw[->] (sm) -- (wo); \draw[->] (wo) -- (p1); \draw[->] (p1) -- (ln2); \draw[->] (ln2) -- (w1);
\draw[->] (w1) -- (ge); \draw[->] (ge) -- (w2); \draw[->] (w2) -- (p2); \draw[->] (p2) -- (out);
\draw[->] ($(x.center)+(3mm,0)$) -- ++(0,25mm) -| (p1.north);
\draw[->] ($(p1.east)+(3.5mm,0)$) -- ++(0,25mm) -| (p2.north);
\node[ann, below=1mm of ln1] {$0$};
\node[ann, above=0.5mm of wq] {$B(d,d_h)$ per head, each};
\node[ann, above=0.5mm of qk, xshift=6mm] {$0$ (within a map)};
\node[ann, below=1mm of sm, xshift=9mm] {$0$ (within a map)};
\node[ann, below=1mm of wo] {$B(hd_h,d)$};
\node[ann, below=1mm of p1] {$0$};
\node[ann, below=1mm of ln2] {$0$};
\node[ann, below=1mm of w1] {$B(d,d_{\rm ff})$};
\node[ann, above=1mm of ge, fill=white, inner sep=1pt] {cut: $\min(d,d_{\rm ff})$ maps,\\$\log_2\nu(n,d_{\rm new})$ each};
\node[ann, below=1mm of w2] {$B(d_{\rm ff},d)$};
\node[ann, below=1mm of p2] {$0$};
\node[lf, minimum width=8mm, minimum height=4mm] (k1) at ($(wv)+(-2.2,-1.6)$) {};
\node[right=1mm of k1, font=\rmfamily\small] {learnable linear fold: chooses directions};
\node[ct, minimum width=8mm, minimum height=4mm] (k2) at ($(k1)+(7.0,0)$) {};
\node[right=1mm of k2, font=\rmfamily\small] {nonlinear fold (cut): chooses where to cut};
\node[fx, minimum width=8mm, minimum height=4mm] (k3) at ($(k2)+(7.9,0)$) {};
\node[right=1mm of k3, font=\rmfamily\small] {fixed fold or align: $0$};
\node[font=\rmfamily\small, anchor=east] at ($(out.east)+(0,-2.45)$)
  {$L_{\rm block}=3h\,B(d,d_h)+B(hd_h,d)+B(d,d_{\rm ff})+B(d_{\rm ff},d)+\min(d,d_{\rm ff})\log_2\nu(n,d_{\rm new})$};
\node[font=\rmfamily\small, anchor=north] at ($(x.center)+(0.2,-0.15)$) {$x$};
\end{tikzpicture}}
\end{center}
\caption{A generic pre-norm transformer block as a $QF$ program. Learnable
projections choose directions, $B(k,n)$ once per layer. The GELU is
the block's cut, $\log_2\nu(n,d_{\rm new})$ for each of its
$\min(d,d_{\rm ff})$ counted maps. Scores, softmax, value aggregation,
normalization and the residual sums contribute $0$.}
\label{fig:block}
\end{figure}
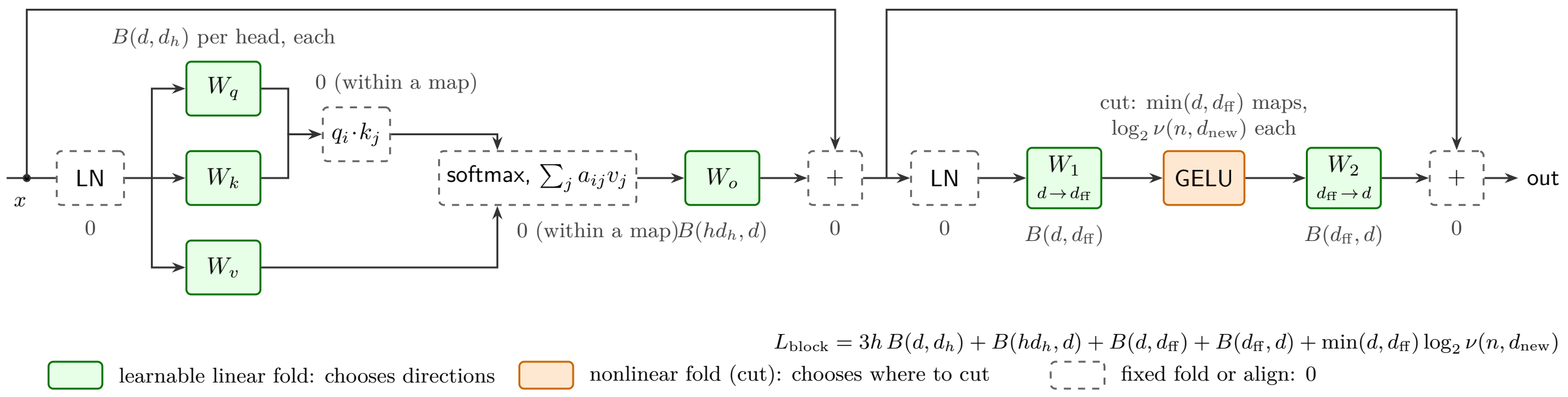

\Cref{fig:block} applies the count to a transformer block; there $n$ is the
number of token positions, $d$ the width, and $d_{\rm new}$ the coefficients
first reaching the cut. The query, key and
value projections of each head are learnable linear folds that choose $d_h$ of
$d$ directions, $B(d,d_h)$ each, and the output projection reads the $hd_h$
head outputs. The scores and the aggregation weights combine positions within
a map, with the same weights for every channel of a head, and so contribute
$0$. The activation of the feed-forward branch is the block's cut.

\subsection{Capacity and cost are complementary}
\label{sec:capacitycost}

For a dense $k\times k$ convolution from $c_{\rm in}$ to $c_{\rm out}$ maps on
an $H\times W$ output grid, followed by a ReLU that is the first cut its
coefficients reach,
\begin{gather*}
 L_{\rm conv}=B(k^2c_{\rm in},c_{\rm out})
 +\min(c_{\rm out},k^2c_{\rm in})\log_2\nu(HW,k^2c_{\rm in}),\\
 \mathrm{Par}=k^2c_{\rm in}c_{\rm out},\qquad
 \mathrm{MAC}=HW\,\mathrm{Par}.
\end{gather*}
Holding channels and kernel fixed, a larger grid raises the cut term, at most
linearly, and MACs linearly. Holding input channels, kernel, and grid fixed,
Par and MAC grow linearly with output width; the cut term saturates at
$c_{\rm out}=k^2c_{\rm in}$, where the direction term vanishes. Kernel size enters $L$ through the
directions each kernel reads, while adding a counted activation can change
$L$ without changing parameters or MACs under our convention.

The measured block family in \cref{fig:gate}a exhibits both directions:
equal costs with different $L$, and equal $L$ with different costs. Thus
$(L,\mathrm{Par},\mathrm{MAC})$ resolves distinctions absent from either
capacity or cost alone. $L$ and cost are two indicators of accuracy that act
together: accuracy tends to rise with $L$, and at comparable $L$ deeper
candidates score lower.
Selection uses $L$ as the constraint: the threshold screens the candidates,
and the trade between accuracy and cost among those that clear it is left to
the user.

\section{Familiar Architectures as Special Cases}
\label{sec:cases}

The grammar gives a common view of architectures usually treated as
separate families. For each, the same questions apply: which supports
are exposed, how their responses are combined, which distinctions can
be discarded, and what the implementation costs. Naming a backbone
restricts these choices to a sub-family of $QF$ programs.

\paragraph{CNNs: shared local responses composed into larger patterns.}
In \cref{eq:stage}, $Q$ extracts translated patches, $F_W$ forms shared
responses, and activation and aggregation determine which distinctions
remain. Stacking stages builds larger-support patterns from local ones.
Weight sharing and local connectivity reduce the resources required to
expose repeated structures. They do not restrict the task's patterns to
local supports: the composed support is the union of its dependencies.
This matches the view of convolution as shared local processing
\citep{lecun1998} and the advantage of deep hierarchies on compositional
functions \citep{poggio2017}.
Changing a spatial kernel alters span, cost, and the directions each kernel
reads. Changing where activations sit can instead alter $L$ at the same
parameter and MAC counts. Global average pooling additionally shows why a prescribed
invariance is not a complete account of folding: distinct inputs outside
the same symmetry orbit can share a mean (Proposition~\ref{prop:convavg}).

\paragraph{Transformers: response-controlled combination across token supports.}
In a vision transformer \citep{vaswani2017attention,dosovitskiy2021}, patch
extraction first aligns input groups; the embedding produces their
responses. Query and key projections form controller responses, and the
pairwise score combines their channels. Softmax produces weights for
aggregating values over token positions. Under the ledger, the query, key and
value projections choose directions, whereas the score and the aggregation
combine positions within a map and add nothing. Head concatenation,
output projection, residual addition, and the feed-forward branch then
continue the joint response construction (\cref{fig:block}). Dense
attention exposes global dependencies in one block, with quadratic
token-pair work. What separates it from a CNN is how supports are exposed
and composed, and at what cost.

\paragraph{State-space mixers: extending the support mechanism.}
The Mamba mixer \citep{gu2023mamba} adds a prefix align $Q_{\rm ssm}$: position $t$ receives
responses on $\{0,\ldots,t\}$ through the declared selective scan.
Local convolution, controller responses, product gating, and output
projection use the same remaining roles. Its scan parameterization and
computation are charged to cost. This example shows how a new support
mechanism extends the dictionary while retaining the same construction
and comparison questions.

\paragraph{What the common view enables.}
A dense MLP exposes global supports immediately; a CNN can realize some
of the same responses with local sharing at lower cost. Attention and
state-space mechanisms offer other support/composition choices. The
framework separates this structural choice from whether it covers the
task and whether the learning budget suffices. Detailed constructions are in \cref{app:canonical}.

\section{Pre-training Diagnosis and Model Construction}
\label{sec:apps}

\subsection{Diagnosing coverage and failure}
\label{sec:diagnosis}
\label{sec:correct}

The two postulates suggest a sequence: identify a task-generating joint
response, assess whether the architecture covers it, and evaluate the
learning budget. For known patterns, an explicit realization $f_E$, an affine decoding map
$\delta$ with $p=\delta\circ f_E$, and an admissible readout $r\circ\delta$
certify coverage.
Under EP\ref{princ:cost}, sufficient declared budgets then imply a
successful admissible initialization.

Different joint pattern realizations can induce different partitions of the
input domain. The fiber criterion characterizes which of these partitions
preserve the distinctions required by the task. It provides a semantic link
between pattern exposure and task realizability, while construction and
screening operate on the formal ledger.

Fibers partition
\emph{complete inputs} in $X$, such as images, by equality of their
cumulative representations; they do not partition pixels within an image.
Let $\pi_f$ be the fiber partition of $f$, let $\pi_L$ be the label
partition, and let $\preceq$ mean refinement. Include all branches still
available downstream in $f$.

\begin{proposition}[Exact decision-losslessness criterion]
\label{prop:correct}
A representation $f$ admits a deterministic readout $g$ on
$\operatorname{im}f$ with $y=g\circ f$ if and only if
$\pi_f\preceq\pi_L$.
\end{proposition}
Indeed, $g(f(x))=y(x)$ is well defined exactly when every fiber carries
one label. Membership of $g$ in a restricted readout family is an
additional condition; failure of a linear readout alone does not imply
a collision.

\begin{theorem}[Irreversibility]
\label{thm:irreversible}
For $f:X\to Z$ and $h:Z\to W$, $\pi_f\preceq\pi_{h\circ f}$.
Once two differently labelled inputs have the same cumulative representation,
no downstream deterministic computation can distinguish them.
\end{theorem}

A collision proved for every allowed parameter rules out the architecture;
a collision for one trained parameter choice rules out only that
realization. These statements require neither empirical postulate.
A linear representation $P$ loses no decision exactly when
$\ker P\subseteq N_y$, the directions along which $y$ does not change
(\cref{thm:linear}).

\subsection{Calibrating a capacity floor}
\label{sec:calibration}

For natural tasks the required joint tuple is unknown, and so is the
number of combinations it would need. The threshold belongs to the task,
under a declared dictionary and protocol, not to any model. A reference that
meets its declared performance shows that its capacity suffices, so the $L$
read off it is an upper bound on what the task requires at that performance; a reference with larger
$L$ gives a looser bound, and the reference with the smallest $L$ meeting
the same declared performance the tightest. We adopt this bound as a
conservative screening threshold, so the procedure may exclude successful
architectures with smaller capacity. Fix a
reference regime, response-width requirement $k$, measurement stage, and
threshold $L_{\rm target}$ before evaluating candidates.

Capacity is used as a floor. Above it, $L$ still orders accuracy roughly,
alongside cost: at comparable $L$, deeper candidates score lower. Passing the calibrated $L$ threshold predicts joint coverage
within the declared family. Conditional on coverage, EP\ref{princ:cost}
posits that exact realization is reachable from some admissible
initialization within sufficient declared budgets. Experiments on screened
candidates jointly test the coverage prediction and the resource
calibration.

\subsection{Constructing within a finite family}
\label{sec:selection}

Let $\Acal_0$ be a finite family with a declared dictionary, wiring,
widths, readouts, and resource bounds. Attach a readout only at a completed
full-span stage with width at least $k$ and cumulative
$L_{\le\ell}\ge L_{\rm target}$.
Let the admitted set $\Acal$ contain the candidates passing this structural
screen and all cost bounds. The trade between accuracy and cost within $\Acal$ is the user's. When a
least-cost member is wanted, for
\mbox{$\Khat(E)=(\Dalg(E),\operatorname{Par}(E),\operatorname{MAC}(E))$}, with
$\Dalg$ the algebraic depth (Definition~\ref{def:depth}), and a
cost objective $J$ fixed before construction, choose
\begin{equation}
 \min_{E\in\Acal}J(\Khat(E)),
 \label{eq:select}
\end{equation}
or return the nondominated cost vectors. Depth is a cost in its own right:
deeper networks are harder to optimize \citep{he2016deep}.

\begin{proposition}[Budgeted selection]
\label{thm:selection}
Finite enumeration finds a minimum-cost admissible candidate whenever one
exists. Pruning a prefix whose monotone budget is exceeded, or whose valid
final-objective lower bound exceeds an incumbent cost, preserves an optimum.
\end{proposition}

The proof and procedure are in \cref{app:selection,app:construction}; $L$
is computed by arithmetic, and training then tests the selected candidates'
performance.

\section{Experiments}
\label{sec:experiments}

Protocols and registries are in \cref{app:experiments,app:artifacts}. The
counting rules have been refined through both structural analysis and
empirical investigation.

We examine four questions. Can the framework reproduce familiar architectures
exactly? Can it identify structural obstructions before training? Can it
predict the effects of a repair? And when the required patterns are unknown,
can its capacity estimate guide architecture selection?

\subsection{The class is exact}
Independent QF and reference implementations agree in double precision over
five parameter draws and four input batches per draw. ResNet blocks with and
without downsampling agree to maximum forward error $1.8\times10^{-14}$ and
relative parameter-gradient error $7.0\times10^{-14}$; the pre-norm ViT block
agrees exactly; the mixer of an official Mamba-130M agrees to
$3.6\times10^{-11}$ and $1.4\times10^{-10}$ and needs one additional align,
the prefix scan.

\subsection{Coverage, decided before training}
\label{sec:coverage-exp}

\paragraph{EP1 on a complete domain.}
On all $512$ binary $3\times3$ images, six pattern grammars were declared
first and seven tasks defined independently, one held out until the grammars
were fixed. For each pair, exhaustive
search decides whether responses collide across labels (Proposition~\ref{prop:correct}),
and an exact linear program decides whether the declared affine readout
realizes the task (\cref{tab:p1enum}). Every verdict carries an integer certificate
(\cref{app:p1enum}).

\begin{table}[h]
\caption{EP1 on all $512$ binary $3\times3$ images. C: responses
collide across labels; I: no collision, but no affine readout; F: feasible.}
\label{tab:p1enum}
\begin{center}
\small
\setlength{\tabcolsep}{4pt}
\begin{tabular}{@{}lccccccc@{}}
\toprule
grammar & bar & corners & majority & parity & mirror & corner XOR & held out \\
\midrule
single pixels & I & I & F & I & I & I & I \\
adjacent pairs & I & I & C & C & I & I & I \\
all pairs & F & F & F & I & F & F & F \\
$2\times2$ window counts & C & C & C & C & C & C & C \\
rows and columns & F & C & F & I & C & C & C \\
whole image & F & F & F & F & F & F & F \\
\bottomrule
\end{tabular}
\end{center}
\end{table}

Single pixels keep all information, yet six of seven tasks are unreadable;
$2\times2$ counts lose it on every task; all pairs fail only parity, and by
readout. The certificates distinguish information loss from insufficient readout expressivity.

\paragraph{Certificates on toy and real inputs.}
\emph{An enumerable task.} On an $8$-bit task, two architectures identical in encoder, parameters, MACs,
and depth differ only in which input pairs a zero-parameter gather exposes.
For the local gather an explicit pair of inputs with different labels
collides for every weight (Proposition~\ref{prop:tfar-separation}); for the far gather
a witness realizes the task on all $2^8$ inputs. Trained on half the domain,
the far architecture reaches full-domain accuracy $1.000$ in every seed; the
local one stops at $0.745$.

\par\smallskip\noindent\emph{Natural images.} CIFAR-10 \citep{krizhevsky2009learning} is cut into $2\times2$
tiles and permuted, with the permutation as label. A ViT without position
embedding is invariant to tile permutations at every weight (checked at
initialization to $4\times10^{-7}$), so every readout is at chance, and three
seeds give $3.9$--$4.7\%$ against $4.17\%$. With position embedding the task
is learnable ($26$--$33\%$ in two of three seeds). Sixteen patterns declared
before labels were inspected---seam continuity, seam gradients, tile
orientation, content at slot---reach $34.7\%$, eight times chance, with the
declared affine readout alone, above all $3{,}072$ raw pixels ($28.0\%$).
Published results without position embedding fall on the same lines
(\cref{tab:nope}).

\par\smallskip\noindent\emph{Repair.} The certificate also names the repair: on a second
enumerable task, restoring the response a fold had removed raises accuracy
from $88.9\%$ to $98.4\%$, while widening the same fold leaves it at
$89.1\%$.

\paragraph{Failure is cost.}
A rule for the training budget, calibrated at $4$, $6$ and $8$ inputs and
then frozen, predicted every held-out run of the task-matched pair-gather
architecture and underestimated the budget of an unrestricted MLP at $10$ and
$12$ inputs; this refutes the extrapolation, not EP\ref{princ:cost}. An explicit witness certifies that the MLP covers the task
(\cref{app:experiments}). We then attempted to falsify EP\ref{princ:cost} on a
predeclared set of $30$ seeds at four times each optimizer's extrapolated budget: failure
for every seed would be a counterexample. Under SGD, $28/30$ and $26/30$
seeds reach an exact realization at $10$ and $12$ inputs; the same seeds
under Adam reach $30/30$ at both. Increasing the
training budget let the same architecture reach an exact realization.
The two failures, of the local gather above and of the MLP here, call for
different interventions. The local gather must change what it exposes. The MLP
already covers the task and succeeds with a larger training budget.

\subsection{Selection before training}

\paragraph{Whole benchmark spaces.}
On NAS-Bench-201 \citep{dong2020nasbench201} and NAS-Bench-101
\citep{ying2019nasbench101} $L$ is computed for every cell, $15{,}625$ and $423{,}624$,
with the threshold read from a standard residual block written as a cell
(\cref{app:nas}). Parameter count and FLOPs are known to be strong baselines,
which existing zero-cost proxies do not consistently outperform
\citep{krishnakumar2022nbsuitezero,li2023zico}.

\par\smallskip\noindent\emph{Ranking.}
Across all $13$ comparisons in \cref{tab:spearman,tab:spearmanfam}, $L$
achieves the highest Spearman correlation with accuracy among the measures
evaluated on the same architectures, and the highest Kendall's $\tau$
(\cref{tab:kendall}).
On both spaces and every dataset, $L$ ranks accuracy above
every cost measure and every training-free proxy we scored, over the whole
space or on the cells where a proxy was scored (\cref{tab:spearman}). Over all of NAS-Bench-201 its Spearman correlation is
$0.846$, $0.831$ and $0.812$ on CIFAR-10, CIFAR-100 and ImageNet16-120,
against at most $0.822$ for parameter count and $0.770$ for a proxy; on the
$2{,}000$ cells where every proxy was scored, ZiCo comes closest
($0.777$--$0.789$ against $0.811$--$0.842$). On NAS-Bench-101, $L$
rank-correlates at $0.684$ against $0.435$ for parameter count over the whole
space ($0.78$ for a linear fit of the ranks of $L$ and the algebraic depth),
and at $0.849$ against $0.842$ for ZiCo on the $400$ cells scored by
the proxies. The same holds for ViT-Lite and the residual blocks: on ViT-Lite $L$ reaches $0.97$ against $0.84$
for parameter count, on the $140$ residual blocks $0.87$ and $0.85$ against at
most $0.37$ for a cost, and on the $14$ residual blocks scored by the proxies
it leads NASWOT, the closest, by $0.04$--$0.09$ (\cref{tab:spearmanfam}).

\par\smallskip\noindent\emph{Screening.}
On NAS-Bench-201, $44.4\%$ of all cells fall below $90\%$ on CIFAR-10; above
the threshold $1.2\%$ do, and every one of the $2{,}140$ cells above it
reaches $87.1\%$. Within the reference's cost, the $260$ admitted NAS-Bench-201 cells average
$92.15\%$, $67.79\%$ and $38.60\%$ against $85.47\%$, $59.30\%$ and $31.45\%$
for the $12{,}104$ excluded, and the $269{,}024$ admitted NAS-Bench-101 cells
average $90.58\%$ against $86.17\%$ for the $94{,}130$ excluded
(\cref{tab:sets}). On NAS-Bench-101, $25.9\%$ of the cells above the threshold
fall below $90\%$, against $38.7\%$ of the space. These failures concentrate
in the deep cells: by quartile of algebraic depth, $9.7\%$, $13.0\%$,
$21.2\%$ and $59.2\%$ of the cells above the threshold fall below $90\%$,
consistent with depth as a cost (EP2; \cref{tab:depth101}).

\begin{figure}[t]

\begin{center}
\includegraphics[width=\textwidth]{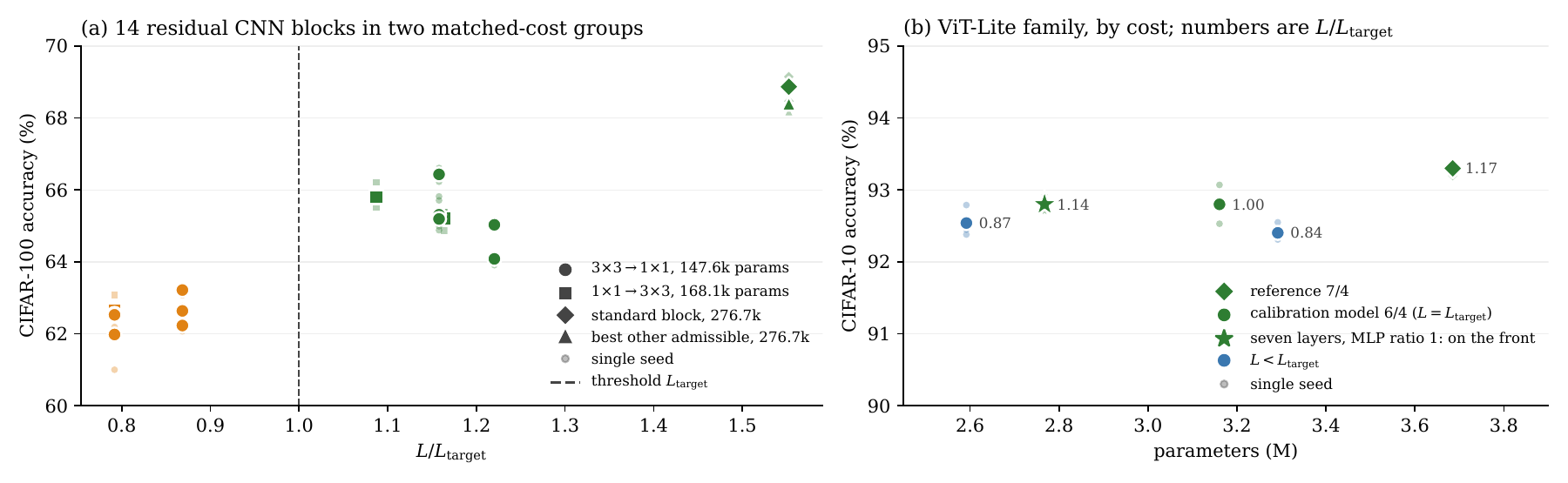}
\end{center}
\caption{Accuracy after training against $L$ before training. Large
markers are means over three seeds, small points single seeds; green has
$L\ge L_{\rm target}$, orange and blue have $L<L_{\rm target}$. (a) Fourteen
residual blocks on CIFAR-100, cost matched within each kernel order, the
standard block (diamond), and the best of the other $38$ admissible blocks
(triangle; the standard block's cost); the threshold is read from a structural variant chosen before they
were trained. (b) ViT-Lite on CIFAR-10 against parameters; the threshold is the
capacity of the smallest reported reference, 6/4, and the star marks the
seven-layer configuration that shares the cost front with it.}
\label{fig:gate}
\end{figure}

\paragraph{The vision-transformer family.}
The ViT-Lite family on CIFAR-10 has $24$ members (depth, width, MLP ratio;
patch $4$); its threshold is the capacity of the smallest reported
reference, ViT-Lite-6/4 \citep{hassani2021escaping}. Computing $L$ for all $24$ took
seconds; all 24 were trained with the reference recipe (\cref{fig:gate}b;
\cref{tab:vit}). Within the cost bound the threshold admits three members,
ViT-Lite-7/4, ViT-Lite-6/4, and a seven-layer configuration with MLP ratio $1$
and $12\%$ fewer parameters than ViT-Lite-6/4; all three score at least
$92.80\%$, and every one of the $19$ excluded scores lower, at most $92.54\%$.
The hand-designed ViT-Lite-6/4 and the seven-layer configuration form the cost
front of the admitted set. In the same family the published patch-$8$
and patch-$16$ models have more parameters than patch $4$ and lower accuracy;
their $L$ falls with accuracy.

\paragraph{What $L$ sees that cost does not.}
A matched-cost comparison trains $14$ of $140$ enumerated residual-block schemas on CIFAR-100
with three seeds. Their parameters differ only by kernel order, and their
MACs and depth are identical within each order: cost cannot separate them.
The ledger admits seven and excludes seven, and the admitted seven are the
seven most accurate ($64.1$--$66.4\%$ against $62.0$--$63.2\%$), with no
interleaving. The criterion is one structural fact, whether a nonlinearity
separates the block's two convolutions; without it the two compose into one
linear fold and $L$ falls below the threshold (\cref{fig:gate}a,
\cref{tab:a5}). The separation holds run by run: the lowest of the $21$
admitted runs ($63.9\%$) is above the highest of the $21$ excluded
($63.3\%$). All $140$ schemas were then trained: among the $80$ within the cost
bound, every one of the $330$ equal-cost pairs of an admitted and an excluded
schema has the admitted one more accurate, on both CIFAR-100 and CIFAR-10
(\cref{tab:equalcost}; all groups in \cref{tab:a5full}).

\begin{table}[h]
\caption{The four equal-cost groups of residual schemas that contain both
admitted and excluded schemas: the highest accuracy among the excluded and the
lowest among the admitted (\%). The $330$ pairs are the products of the group
sizes.}
\label{tab:equalcost}
\begin{center}
\small
\begin{tabular}{@{}rccccc@{}}
\toprule
& & \multicolumn{2}{c}{CIFAR-100} & \multicolumn{2}{c}{CIFAR-10} \\
Par & adm.\ $\times$ exc. & exc., highest & adm., lowest & exc., highest & adm., lowest \\
\midrule
$147{,}632$ & $5\times6$ & $63.22$ & $\mathbf{64.08}$ & $89.02$ & $\mathbf{90.40}$ \\
$163{,}760$ & $6\times9$ & $59.56$ & $\mathbf{63.89}$ & $87.08$ & $\mathbf{89.41}$ \\
$168{,}112$ & $5\times6$ & $63.67$ & $\mathbf{64.90}$ & $89.27$ & $\mathbf{89.98}$ \\
$184{,}240$ & $12\times18$ & $62.09$ & $\mathbf{62.72}$ & $87.80$ & $\mathbf{88.77}$ \\
\bottomrule
\end{tabular}
\end{center}
\end{table}

\par\smallskip\noindent\emph{Capacity and accuracy.} $L$ orders accuracy roughly: at equal cost, the two-ReLU block has slightly
more capacity and less accuracy, its second ReLU sitting before the residual addition
\citep{he2016identity}.

\par\smallskip\noindent\emph{Parameter efficiency.} The threshold admits $39$ schemas, and the
trade between accuracy and cost among them is the user's. Among them is a
block with high accuracy at low cost, the one-ReLU block, which we call the
ledger's block: it has $53\%$ of the standard block's parameters and scores
$2.4$ points below it. It is the most accurate after training of the five
admitted schemas that share the lowest cost, which average $65.21\%$, $3.7$
points below the standard block; of the $28$ cheaper than the standard block
it scores highest. Narrowing the standard block to
the same parameters loses $3.8$ (interpolated between widths $11$ and $12$).

\par\smallskip\noindent\emph{Comparison with pruning.} Post-training filter pruning of ResNet-20
to $34$--$43\%$ fewer parameters loses $1.0$--$2.7$ points (\citealp{zhang2023lfp}; their method, LFP, is
fine-tuned for $300$ epochs); the ledger's block achieves a
comparable parameter--accuracy trade-off with no prior training
(\cref{tab:pruning}).

\par\smallskip\noindent\emph{Merge and depth.} At equal
parameters and MACs, replacing addition with a max merge, written
$b+\operatorname{ReLU}(a-b)$, raises $L$ by $112$ bits in both pairs of ResNet-20 variants that differ only
in the merge, and lowers accuracy by $1.43$ and $0.28$ points (\cref{tab:surgery}). Across all $39$ admissible blocks (\cref{app:a5all}), those
three convolutions deep ($\Dalg=21$) average $63.8$--$64.2\%$, below the
two-convolution blocks with fewer parameters ($65.2$--$65.3\%$), consistent
with depth as a cost (EP2).

\begin{table}[t]
\caption{The ledger's block, the most accurate of the five admitted blocks at the lowest cost on CIFAR-100, across tasks (accuracy,
\%); two seeds, three for CIFAR-10 and CIFAR-100; same recipe, flips off for digits. C-100 super: the twenty
superclasses of CIFAR-100. Par: parameters of the CIFAR-100 network.}
\label{tab:tasks}
\begin{center}
\small
\setlength{\tabcolsep}{4pt}
\begin{tabular}{@{}lrrrrrrr@{}}
\toprule
 & Par & MNIST & Fashion & SVHN & CIFAR-10 & C-100 super & CIFAR-100 \\
\midrule
ledger block & 147,632 & 99.73 & 94.85 & 96.50 & 91.21 & 77.59 & 66.43 \\
standard & 276,656 & 99.68 & 94.89 & 96.78 & 92.35 & 79.02 & 68.87 \\
\bottomrule
\end{tabular}
\end{center}
\end{table}

\paragraph{Across tasks.}
At about half the standard block's parameters, the same block is within
$0.3$ points of it on MNIST, Fashion-MNIST, and SVHN, and $1.1$--$2.4$
points below on the natural-image tasks (\cref{tab:tasks}).

\paragraph{Inside a searched space.}
AutoFormer searched ViT architectures on ImageNet \citep{deng2009imagenet} by training a supernet
\citep{chen2021autoformer}. For $200$ subnets of its tiny space, ViT-Bench-101
\citep{wei2024autoprox} trains each one individually with distillation on
CIFAR-100, Flowers and Chaoyang. The threshold read from AutoFormer-T admits
$180$ and excludes the $20$ subnets of width $192$ and depth $12$. On the three
datasets the admitted average $77.57\%$, $67.98\%$ and $84.69\%$, the excluded
$75.74\%$, $66.50\%$ and $84.32\%$, and $L$ ranks the $200$ with Spearman
$0.75$, $0.85$ and $0.43$, against $0.64$, $0.85$ and $0.43$ for parameter
count. For $100$ of the subnets the benchmark also reports training without
distillation. There the same subnets score $8.7$, $14.1$ and $3.1$ points
lower on average, and $L$ correlates with accuracy at $-0.44$, $0.43$ and
$0.09$ (parameter count $-0.47$, $0.45$ and $0.07$), against $0.80$, $0.86$
and $0.42$ on the same $100$ with distillation, which is to some extent
consistent with EP\ref{princ:cost}.

With weights inherited from the supernet and no training of their own, the
same $200$ subnets show no ordering: on ImageNet their accuracies correlate
with $L$ at $-0.17$, and with their own trained accuracies at $-0.04$ to
$-0.10$. In the base space ($1{,}001$ subnets, inherited weights only;
\citealp{ho2024oodvitnas}) all lie within $0.56$ points, $L$ correlates at
$0.12$, and the $775$ admitted average $82.08\%$ against $82.02\%$ for the
excluded (\cref{tab:sets}). Only a network trained on its own finds the
patterns that belong to it; the patterns in a supernet's weights trace back to the
original input through the whole supernet, rather than to the input of the
subnetwork. This bears out EP\ref{princ:pattern}: information is pattern. The language-model case is in \cref{app:lm}.

\section{Conclusion}

Architectures are programs of aligns and folds; convolution, attention, and
state-space mixing are members of one class, exactly. From the architecture
alone, the ledger estimates the ways a structure can
transform the basis of the patterns it exposes, and fibers tie that exposure
to what a task needs. The framework supports diagnosis before training. $L$
ranks whole benchmark spaces more strongly than cost and outperforms every
evaluated training-free proxy on its comparison set, and with $L$ as a
threshold the framework screens declared families before training, leaving
the trade between accuracy and cost among the admitted candidates to the user. An architecture determines,
before learning begins, which distinctions can be formed, which can coexist,
and which, once lost, no amount of training can recover. We hope that aligning and folding will
serve as a foundation for a broader theory of neural architectures,
encompassing their representation, analysis, and construction. We look forward
to extending the dictionary of primitives and exploring the architectures it
makes possible.

\subsection*{AI use statement}
The core ideas, including the conceptual framework and the two empirical
postulates, originated with the authors. Every definition, counting rule, and
experimental design was decided by the authors. Generative AI tools assisted with wording, literature
search, feedback on drafts, and implementing training and audit scripts to
author-specified protocols. The authors checked all such output and take full responsibility
for the text, proofs, code, and results.

\bibliography{drf}
\bibliographystyle{tmlr}
\clearpage
\appendix
\section{Appendix}
\subsection{Proofs}
\label{app:proofs}

\subsubsection{Convolution and invariant averaging}

\begin{proposition}[Translation commutants and invariant averages]
\label{prop:convavg}
Let $U$ be a finite cyclic grid. A linear map $L$ between feature fields on $U$ commutes with every translation if and only if it is a block-circulant convolution. On a declared reachable domain $\mathcal R$, its response map introduces no collision on the reachable domain precisely when
\[
\ker L\cap(\mathcal R-\mathcal R)=\{0\};
\]
otherwise the nonzero intersection produces reachable collisions.

Let a finite group $G$ act orthogonally on a feature space through $T_g$, and set
\[
P_G=\frac{1}{|G|}\sum_{g\in G}T_g.
\]
Then $P_G$ is the orthogonal projection onto the invariant subspace. On a $G$-stable task domain $X$, let $R_G$ be the orbit relation, $x\,R_G\,x'$ iff $x'=T_gx$ for some $g\in G$, and let $R_{P_G}$ be equality under $P_G$. Then $R_G\subseteq R_{P_G}$, with equality exactly when the induced map $X/G\to\operatorname{im}P_G$ is injective. Hence averaging is decision-lossless exactly when $\pi_{P_G|_X}\preceq\pi_L$; invariance alone does not prevent over-folding.
\end{proposition}

For the convolution claim, commutation forces the spatial column at every site to be the corresponding translate of the column at the origin, which is exactly the block-circulant form; the converse follows by reindexing the convolution sum. For averaging, reindexing gives $P_GT_h=P_G$ and $P_G^2=P_G$, while orthogonality gives $P_G^*=P_G$. Thus $P_G$ is the stated projection. Every orbit lies in one fiber, and equality of the two relations is precisely injectivity of the induced orbit map. The final claim is Proposition~\ref{prop:correct}.

\subsubsection{Irreversibility}
If $f(x)=f(x')$, then $h(f(x))=h(f(x'))$, so every $f$-fiber is contained in an $(h\circ f)$-fiber. If an identified pair has different labels, it remains identified under every downstream composition and Proposition~\ref{prop:correct} rules out an exact readout.

\subsubsection{Canonical fiber factorization}
For a deterministic map $g:Z\to Z'$, define $z\sim_g z'$ iff $g(z)=g(z')$.
Then $g=\iota_g\circ F_g$ factors canonically as
\[
 Z\ \overset{F_g}{\twoheadrightarrow}\ Z/{\sim_g}\ \overset{\iota_g}{\hookrightarrow}\ Z',
 \qquad \iota_g([z])=g(z).
\]
The quotient $F_g$ is surjective by construction, and $\iota_g$ is well
defined and injective because $[z]=[z']$ exactly when $g(z)=g(z')$.

\subsubsection{Preservation under composition}
\label{app:preservation}
Write $R_G=\{(x,x'):G(x)=G(x')\}$ for the fiber relation of a map $G$. For
joint outputs $H(x)=(F(x),B(x))$,
\[
 R_H=R_F\cap R_B,
\]
so $H$ discards only distinctions both outputs discard, regardless of
implementation wiring; $B$ need not itself be injective. An additive residual
map $H(x)=x+b(x)$ is injective whenever $b:\mathbb R^d\to\mathbb R^d$ is
$\lambda$-Lipschitz with $\lambda<1$, since
\[
 \|H(x)-H(x')\|\ \ge\ (1-\lambda)\,\|x-x'\|.
\]

\subsubsection{Budgeted selection}
\label{app:selection}
Finite operator, wiring and width choices, together with a finite bound on
internal operations, give a finite construction tree. If a prefix exceeds a
budget nondecreasing under extension, every completion also exceeds it.
Removing that prefix therefore removes no within-budget candidate. Checking
all remaining completions against the declared structural requirements and
comparing total costs proves the proposition. If later graph simplification
can reduce a cost, early pruning requires a valid lower bound on final cost;
otherwise that cost is checked only on completed networks. Likewise, if a
prefix has a lower bound on final objective exceeding the cost of an already
completed admissible candidate, none of its completions can improve that
candidate. Updating this incumbent bound therefore preserves an optimum.

\subsubsection{Construction procedure}
\label{app:construction}
Inputs are a finite grammar and wiring family, finite width choices, a
finite bound on internal operations, a declared response-width requirement
$k$, a cumulative capacity threshold $L_{\rm target}$, resource bounds, and
a cost objective $J$. A candidate state retains original-input supports,
provenance, the reduced expression, capacity, and costs.
The reduction rules of the dictionary are applied before evaluating a
completed expression. The first full-span stage is a useful calibration
location; further full-span stages can be explored within the declared
family when the screen has not yet been met.

\begin{quote}
\small\ttfamily\raggedright
frontier := \{input field\}; candidates := empty set; best := infinity\\
while frontier is not empty:\\
\hspace*{1em}remove one partial construction N\\
\hspace*{1em}if valid final-cost lower bound(N) > best: continue\\
\hspace*{1em}for each legal next stage allowed by the finite family:\\
\hspace*{2em}extend N; propagate supports and provenance\\
\hspace*{2em}apply declared reductions; compute cumulative L and costs\\
\hspace*{2em}if a monotone resource bound is exceeded: continue\\
\hspace*{2em}if full span, width >= k, and L >= L\_target:\\
\hspace*{3em}attach each allowed compatible readout\\
\hspace*{3em}if all final budgets hold: record E; update best\\
\hspace*{2em}if further extension belongs to the family: add to frontier\\
return minimum-J completed candidate, or none in the family\\
freeze the selected structure; then train and evaluate
\end{quote}

Readouts contribute to implementation cost and are excluded from $L$ under
the declared convention. No candidate weights are trained during this
procedure. Prefix pruning uses monotone budgets or valid lower bounds;
if simplification can reduce a cost, the unreduced accumulated value alone
is not a valid pruning bound. A finite operation bound together with finite
primitive, wiring, and width choices makes the tree finite, including when
routing operations have zero arithmetic cost.

\subsubsection{Greedy folding need not minimize atomic transition count}

\begin{proposition}[A finite greedy counterexample]
\label{prop:greedy}
Maximizing the immediate number of newly identified within-label pairs at each admissible fold need not reach $\pi_L$ in the minimum number of atomic transitions in a declared transition graph.
\end{proposition}

Let $X=\{1,\ldots,8\}$ and
\[
\pi_L=\bigl\{\{1,\ldots,7\},\{8\}\bigr\}.
\]
Starting from the discrete partition $\hat0=\{\{1\},\ldots,\{8\}\}$, define
\begin{align*}
\alpha&=\bigl\{\{1,\ldots,5\},\{6\},\{7\},\{8\}\bigr\},\\
\beta&=\bigl\{\{1,\ldots,4\},\{5,6,7\},\{8\}\bigr\},\\
\gamma&=\bigl\{\{1,\ldots,6\},\{7\},\{8\}\bigr\}.
\end{align*}
Declare the admissible atomic fold transitions for this example to be exactly
\[
\hat0\to\alpha,\quad
\hat0\to\beta,\quad
\beta\to\pi_L,\quad
\alpha\to\gamma,\quad
\gamma\to\pi_L.
\]
All five folds are decision-lossless. From $\hat0$, the immediate unordered-pair gains are
\[
\begin{aligned}
\hat0\to\alpha &: \binom{5}{2}=10,\\
\hat0\to\beta &: \binom{4}{2}+\binom{3}{2}=9.
\end{aligned}
\]
The greedy rule therefore chooses $\alpha$ and is forced to take three atomic
transitions $\hat0\to\alpha\to\gamma\to\pi_L$. The alternative
$\hat0\to\beta\to\pi_L$ takes two, which is minimal because the graph has
no direct edge from $\hat0$ to $\pi_L$.

\subsubsection{Locality bound}

\label{sec:obligations}

Dependency span is the largest diameter of input supports available jointly to
a response or readout. It is traced by taking unions of incoming supports,
including control dependencies. Widths depend on a proposed decomposition's
intermediate responses and may be chosen empirically; a final pattern count is
not a universal width bound. Greedy folding can waste atomic transitions (Proposition~\ref{prop:greedy}).

Measure all dependencies on one fixed graph; a pattern may depend on
sites anywhere in $U$, and a required pattern may
reach across the whole field.  Suppose each physical layer, including
resolution changes and the readout at site $o$, communicates within radius
$r>0$.

\begin{proposition}[Locality lower bound]
\label{prop:locality}
Measure the communication radius of each physical layer on the original input
graph, so that a layer of nominal radius $\kappa_\ell$ after accumulated stride
$\prod_{j<\ell}s_j$ has $r_\ell=\kappa_\ell\prod_{j<\ell}s_j$ (\cref{eq:span}).  If
two admissible inputs differing only at a site distance $R$ from $o$ have
different targets, every exact implementation with $D$ physical layers on its
longest path satisfies
\[
\sum_{\ell\le D}r_\ell\ \ge\ R;
\]
for unstrided layers of common radius $r$ this is $D\ge\lceil R/r\rceil$.
\end{proposition}

\begin{proof}
By induction on layers, the output at $o$ depends only on sites within graph
distance $\sum_{\ell}r_\ell$ of $o$. Dependence on a site at distance $R$
therefore requires $\sum_{\ell}r_\ell\ge R$.
\end{proof}

This lower bound constrains the earliest possible full-span stage; the actual stage is found by support propagation.
A library restricted to local communication must propagate a distant dependence
through successive layers; a global primitive can expose it at once. The radius
assumption restricts this implementation class, not admissible pattern supports.
Downsampling enlarges later radii on the input graph, which is why the bound is stated with accumulated stride.

\subsubsection{Linear fold optimum and compositions}
\label{app:linear}
On $\mathbb R^n$ let the decision-null subspace be
\[
N_y=\{v:y(x+tv)=y(x)\ \text{for all }x,t\}.
\]

\begin{theorem}[Linear optimal fold]
\label{thm:linear}
With unrestricted deterministic readouts on the full domain $\mathbb R^n$,
a linear representation $P$ is decision-lossless exactly when
$\ker P\subseteq N_y$. Consequently $\rank(P)\ge n-\dim N_y$, with equality
exactly when $\ker P=N_y$, so $\mathbb R^n\to\mathbb R^n/N_y$ is the maximally
compressed decision-lossless linear fold.
\end{theorem}

Here the domain is all of $\mathbb R^n$, and readouts are unrestricted; the same formula need not apply to a restricted reachable subset.

\begin{proof}
$N_y$ is a subspace. Scaling is immediate; if $v,w\in N_y$, then for all $a,b,t$,
\[
\begin{aligned}
y\bigl(x+t(av+bw)\bigr)
 &=y\bigl((x+tav)+tbw\bigr)\\
 &=y(x+tav)=y(x).
\end{aligned}
\]
For linear $P$, equal representations mean that the input difference lies in $\ker P$. Decision losslessness is therefore equivalent to $\ker P\subseteq N_y$. Rank--nullity gives
\[
\rank(P)=n-\dim\ker P\ge n-\dim N_y,
\]
with equality exactly when $\ker P=N_y$.
\end{proof}

\paragraph{Chains and independent folds.}
If $P_i=L_i\circ P_{i-1}$ are cumulative maps in a linear chain, then $\ker P_{i-1}\subseteq\ker P_i$. Since every map in the declared chain is decision-lossless, each kernel lies in $N_y$.
Conversely, given nested subspaces $\{0\}=K_0\subseteq\cdots\subseteq K_r\subseteq N_y$, set $P_i=I-\Pi_{K_i}$, the identity minus the orthogonal projection onto $K_i$. Nestedness gives $P_iP_{i-1}=P_i$, so choosing $L_i=P_i$ realizes these as cumulative maps with $\ker P_i=K_i$. Because $K_i\subseteq N_y$, every $P_i$ is decision-lossless.
Rank--nullity applied to the restriction $P|_{N_y}$ gives
\[
\dim P(N_y)=\dim N_y-\dim(N_y\cap\ker P).
\]
For decision-lossless $P$, $\ker P\subseteq N_y$, so this dimension is zero exactly when $N_y\subseteq\ker P$, hence exactly when $\ker P=N_y$. Finally, if $N_i\perp N_j$, then the folds $I-\Pi_{N_i}$ and $I-\Pi_{N_j}$ commute because both cross-products of the orthogonal projections vanish; such independent folds need no algebraic serial order.

\subsubsection{Completion of the finite-stage class}
\label{app:completion}

\label{sec:generate}

Finite compositions need not realize every operation exactly, but their limits
can be richer. For compact $K\subset\mathbb R^n$, let
$\mathcal R_{\rm fin}(K,\mathbb R^m)$ denote restrictions of finite
affine--ReLU programs to $K$.

\begin{theorem}[Completion of finite affine--ReLU programs]
\label{thm:relucomplete}
Under the uniform norm, the metric completion of
$\mathcal R_{\rm fin}(K,\mathbb R^m)$ is $C(K,\mathbb R^m)$.
\end{theorem}

For continuous $g$ on compact $K\subset\mathbb R^n$, extend each coordinate continuously to a containing box and triangulate finely enough to obtain a continuous piecewise-affine interpolant with arbitrarily small uniform error on $K$. Every scalar continuous piecewise-affine function is a finite max--min expression of affine functions \citep{ovchinnikov2002}. The identities
\begin{align*}
\max(a,b)&=\operatorname{ReLU}(a-b)+b,\\
\min(a,b)&=a-\operatorname{ReLU}(a-b)
\end{align*}
give a finite affine--ReLU realization. Thus $\mathcal R_{\rm fin}(K,\mathbb R^m)$ is dense in the complete space $C(K,\mathbb R^m)$, which identifies its metric completion. For GELU $\sigma(x)=x\Phi(x)$, with $\Phi$ the standard normal distribution function, on $[-R,R]$ with $R>0$, take the uniform
$k$-interval interpolant $E_k$, $k\ge1$. The mesh width is $h=2R/k$, so
\[
\|E_k-\sigma\|_\infty
\le \frac{(2R)^2}{8k^2}\sup_{|x|\le R}|\sigma''(x)|.
\]
The interpolant is continuous piecewise affine and therefore finite affine--ReLU. Every finite affine--ReLU program is piecewise affine with finitely many regions, whereas
$\sigma''(x)=\phi(x)(2-x^2)$, with $\phi$ the standard normal density, vanishes on no open interval; hence GELU cannot agree with any such finite program on a nontrivial interval.

\subsubsection{Linear spans under structural restrictions}
\label{app:spans}
Both kinds of fold restrict the choices available to a construction. In both
cases the admissible choices still span the corresponding linear space.

\begin{lemma}[Linear folds and the Grassmannian]
\label{lem:choice}
Let $\Phi$ be the linear map from the choice space $\mathbb R^{M_\ell}$ to
the patterns that is induced by a linear fold with fixed incoming responses. If
$m\le\operatorname{rank}\Phi$, then the subspaces
$W\in\operatorname{Gr}(M_\ell,m)$ on which $\Phi$ is injective form a dense
open subset whose Pl\"ucker images span $\bigwedge^m\mathbb R^{M_\ell}$.
\end{lemma}

\begin{proof}
The condition $W\cap\ker\Phi\ne\{0\}$ defines a closed Schubert locus, which
is proper because $m\le\operatorname{rank}\Phi$. Its complement is open and,
the Grassmannian being irreducible, dense. The Grassmannian spans
$\bigwedge^m\mathbb R^{M_\ell}$ under the Pl\"ucker embedding, and a linear
form that vanishes on a dense subset vanishes on all of it, so the dense
subset spans the same space.
\end{proof}

\begin{lemma}[Linear spans within a ReLU region]
\label{lem:relu-span}
Let $X\in\mathbb R^{N\times(d+1)}$ hold the input vectors received at the $N$
positions of a response map, with a last column of ones for the bias, and let
$S$ be a set of positions. Write $D_S$ for the coordinate projection onto $S$
and
\[
 \mathcal C_S=\{w\in\mathbb R^{d+1}:(Xw)_i>0\ (i\in S),\ (Xw)_i<0\ (i\notin S)\}.
\]
If $\mathcal C_S$ is nonempty, then $\operatorname{ReLU}(Xw)=D_SXw$ on
$\mathcal C_S$ and
\[
 \operatorname{span}\{\operatorname{ReLU}(Xw):w\in\mathcal C_S\}
 =\operatorname{im}(D_SX).
\]
If the rows of $X$ are in general position, this space has dimension
$\min(|S|,d+1)$.
\end{lemma}

\begin{proof}
$\mathcal C_S$ is open and nonempty, so it spans $\mathbb R^{d+1}$, and the
image of a spanning set under $D_SX$ spans $\operatorname{im}(D_SX)$. In
general position any $\min(|S|,d+1)$ rows of $X$ are independent, which gives
the rank of $D_SX$.
\end{proof}

Both lemmas concern a single stage. What later stages can reach from a region
and from its span is part of the estimate of \cref{sec:estimate}.

\subsection{Fold mechanisms and symmetry}
\label{app:foldmechanisms}
Extraction and placement align. The linear fold $F_W$ folds whatever kernel
directions it collapses; ReLU folds negative magnitudes; nontrivial
aggregation may fold spatial configurations, and may be the identity, in
which case later convolutions act on the retained field. Global average
pooling shows why symmetry is only one fold mechanism: averaging over a group
$G$ projects onto the invariant subspace, but the relation it induces contains
the orbit relation strictly in general, since distinct orbits may share a
mean; invariance does not prevent discarding more than the group does
(Proposition~\ref{prop:convavg}).

Three examples cover the familiar cases. \emph{Value folds} act on the response
axis, as ReLU does; \emph{spatial folds} identify site configurations, as pooling
does; \emph{interaction folds} remove directions in a product of branches, so
addition $(a,b)\mapsto a+b$ removes every anti-diagonal $(t,-t)$ while
concatenation removes nothing.

Folds quotienting a declared group action form a well-developed subclass, where a
fold is \emph{complete} when invariant and also separating, so $\pi_F=\pi_G$, the partition of $X$ into $G$-orbits,
rather than $\pi_G\prec\pi_F$. Averaging gives only invariance, the over-folding
recorded in Proposition~\ref{prop:convavg}. Sorting realizes the permutation quotient;
bispectral completeness requires its stated nondegeneracy conditions
\citep{zaheer2017,sanborn2023}. The dictionary admits such primitives; it does not
have to invent them.

What matters for a task is whether the cumulative representation preserves
the required label distinctions (Proposition~\ref{prop:correct}); no prescribed symmetry group is
needed. Folds may act differently across regions or channels, with other
outputs retaining distinctions still needed by the task. Their composition
and order are therefore design choices.

Bypass preservation can be realized by linear mixing; one of the simplest
examples is this invertible map retaining $x_2$ alongside the sum:
\[
\begin{pmatrix}0&1\\1&1\end{pmatrix}
\begin{pmatrix}x_1\\x_2\end{pmatrix}
=\begin{pmatrix}x_2\\x_1+x_2\end{pmatrix}.
\]

\subsection{Dictionary-relative depth}
\label{sec:depth}

GELU also exposes a choice that the dictionary makes visible. It is a single primitive in
a library that contains it, while a more elementary affine--ReLU dictionary
admits only finite approximations whose complexity grows as the requested
accuracy is refined. Depth therefore needs two notions.

Fix a dictionary $\mathcal D$, wiring rules, readout family and allowed counting reductions.

\begin{definition}[Algebraic and geometric depth]
\label{def:depth}
The algebraic depth $\Dalg(E)$ of a given architecture $E$ is its
number of linear folds between input and output. Each linear map that carries
one tensor to the next, learnable or fixed, is one: a convolution, a dense
map, an average pool, a direct connection. Aligns, cuts and normalizations
are not counted on their own. Where several tensors are combined into one, by
addition, product or concatenation, nothing is counted, and $\Dalg$
is the mean of its values on the tensors entering, weighted by their widths.
A max pool is written through $\max(a,b)=b+\operatorname{ReLU}(a-b)$, $a$ and
$b$ being positions of one tensor: the difference $a-b$ and the carry of $b$
are fixed linear maps, each counted; over more than two positions it is taken
in order, $a$ being the maximum so far. The geometric depth
$\Dgeo(E)$ counts physical layers on the longest path of an implementation $E$.
\end{definition}

On a network without branches $\Dalg$ is its number of linear folds.
With branches it is a weighted mean, where the depth of an arithmetic circuit
is usually its longest path. Averaging over
branches follows the view of a residual network as a collection of paths of
different lengths \citep{veit2016residual}.

We observe that, at a given $L$, accuracy falls with $\Dalg$ more closely
than with the number of physical layers, i.e.\ the geometric depth $\Dgeo$
(\cref{tab:depth101}). We conjecture
that learnable linear folds count because they compose as a product through
which the signal and its gradient pass, and fixed ones because they generally
reduce rank.

The readout and counting conventions are fixed with the dictionary.
If a construction uses three linear folds in series and a new primitive
realizes the same computation in one, its algebraic depth falls from three to
one.
This expresses the design trade between primitive richness and serial
composition; physical layer count additionally depends on implementation.

\subsection{Cost Formulae}
\label{app:cost}
\label{app:costs}

This section derives the entries of \cref{tab:dictionary} and the cost statements of \cref{sec:cases} under their stated convention. Biases, normalization, embeddings, output heads, nonlinearities, and data movement are excluded unless explicitly mentioned; a multiply followed by its accumulation counts as one MAC. These are excluded because they are small beside the weight matrices, vary with implementation (inference-time batch normalization with fixed statistics folds into the preceding weights, and biases are optional), or scale with the task rather than the architecture (embeddings and output heads grow with vocabulary and class count), as in the non-embedding counts of scaling studies.

\subsubsection{Convolution, pooling, and structural span}

For a grouped convolution at stage $\ell$, each of the $H_\ell W_\ell c_{\mathrm{out},\ell}$ output activations uses
$k_{h,\ell}k_{w,\ell}c_{\mathrm{in},\ell}/g_\ell$ weights and the same number of MACs, for a $k_{h,\ell}\times k_{w,\ell}$ kernel with $g_\ell$ groups. Hence
\begin{align*}
\operatorname{Par}_\ell
&=
\frac{k_{h,\ell}k_{w,\ell}c_{\mathrm{in},\ell}c_{\mathrm{out},\ell}}{g_\ell},\\
\operatorname{MAC}_\ell
&=
\frac{k_{h,\ell}k_{w,\ell}c_{\mathrm{in},\ell}c_{\mathrm{out},\ell}H_\ell W_\ell}{g_\ell}.
\end{align*}
Summing these expressions over $\ell$ gives the convolutional costs of \cref{sec:cnn}.

On a one-dimensional underlying grid, adjacent sites at stage $\ell$ are separated in input coordinates by the accumulated stride $\prod_{j<\ell}s_j$. A kernel of width $k_\ell$ and dilation $d_\ell$ therefore increases dependency diameter by
\[
d_\ell(k_\ell-1)\prod_{j<\ell}s_j.
\]
Adding these increments and capping by the declared domain diameter gives the upper bound of \cref{eq:span}; it is attained when the extreme dependencies are reachable. The same argument applies coordinatewise in higher dimensions. Arbitrary nonlocal supports instead use the union rule of \cref{sec:obligations}. With one nontrivial pattern-forming convolution or pooling operation per stage, the macro-stage order is $N_{\rm conv}+N_{\rm pool}$, the numbers of such convolution and pooling stages; $\Dalg$ is counted as in Definition~\ref{def:depth}.

For a same-resolution layer, an unrestricted dense map from $HWc_{\rm in}$
inputs to $HWc_{\rm out}$ outputs has $(HW)^2c_{\rm in}c_{\rm out}$ parameters
and MACs. It contains a shared local convolution as a constrained parameter
choice. Implementing that choice as a convolution uses
$k_hk_wc_{\rm in}c_{\rm out}$ parameters and
$HWk_hk_wc_{\rm in}c_{\rm out}$ MACs instead. Thus support sparsity and sharing
can reduce the cost of the same response field; these counts alone do not
determine sample cost.

For a pooling window containing $q=k_hk_w$ sites, each output and channel visits $q$ values: max pooling uses $q-1$ comparisons, while mean pooling uses $q-1$ additions and one scaling. Thus its graph work is linear in $H_{\rm out}W_{\rm out}c q$.

\subsubsection{Dense attention and feed-forward blocks}

Here $q,k,v$ denote attention's query, key, and value; $Q$ denotes an align, as throughout. For $n$ tokens of width $d$, $h$ heads of width $d_h$, and feed-forward width $d_{\rm ff}$, assume $h d_h=d$ and that the concatenated value width is also $d$. The $q,k,v$, and output projections each have a $d\times d$ weight matrix, so multi-head attention contributes $4d^2$ parameters and $4nd^2$ projection MACs. Across all heads, forming $qk^\top$ costs $n^2d$ MACs and multiplying the attention weights by $v$ costs another $n^2d$. Softmax and other elementwise work are omitted. A two-matrix FFN contributes $2dd_{\rm ff}$ parameters and $2ndd_{\rm ff}$ MACs. Consequently, for $N_{\rm blk}$ dense transformer blocks,
\begin{align*}
\operatorname{Par}&=N_{\rm blk}(4d^2+2dd_{\rm ff}),\\
\operatorname{MAC}&=N_{\rm blk}(2n^2d+4nd^2+2ndd_{\rm ff}).
\end{align*}

For head $r$, with query and key projections $W_{q,r},W_{k,r}$, the pre-softmax logit has bilinear coefficient
\[
B_r=W_{q,r}W_{k,r}^{\top}/\sqrt{d_h},
\qquad
\rank(B_r)\le \min(d,d_h).
\]
The declared direct-bilinear rank of the tuple of heads is therefore at most $\sum_{r=1}^h\min(d,d_h)$. This calculation concerns the available pre-softmax bilinear forms, not the matrix rank of a realized post-softmax attention matrix. Counting attention and its FFN separately gives $2N_{\rm blk}$ macro stages for this expression, not its algebraic depth. Physical depth $\Dgeo$ requires the chosen implementation to be expanded into the declared physical layers; dense attention already exposes the full input span.

\subsubsection{MLPs and the remaining dictionary entries}

For an MLP with widths $w_0,\ldots,w_L$, layer $\ell$ has $w_\ell w_{\ell+1}$ weights and the same number of per-example MACs. Summation gives
\[
\operatorname{Par}=\operatorname{MAC}
=\sum_{\ell=0}^{L-1}w_\ell w_{\ell+1}.
\]
The first dense layer can couple every declared input site, so its dependency span is $\operatorname{diam}(U)$; the displayed macro-layer count is $L$. Physical depth is counted separately (Definition~\ref{def:depth}). The standard affine--ReLU CNN and MLP families contain no \emph{direct bilinear primitive}; this does not prevent their nonlinear programs from approximating multiplication. When such a primitive $a^\top Bb$ is included, its architecture-only contribution is the maximum rank attainable by an admissible $B$.

The remaining elementary rows follow directly from their response maps. ReLU uses one sign comparison per activation and identifies all negative preactivations with zero. Concatenation $(a,b)\mapsto(a,b)$ is injective and requires no arithmetic beyond writing its output, whereas addition $(a,b)\mapsto a+b$ uses one addition per coordinate and has kernel $\{(t,-t):t\}$. A residual merge has the same linear addition cost, but the boundary map $x\mapsto x+H(x)$ is only conditionally injective; a sufficient condition is given in \cref{app:preservation}.

\clearpage
\subsection{Detailed Operation Dictionary}
\label{app:dictionary}
\begin{table*}[!ht]
\caption{A $QF$ and cost dictionary for common layers. Costs omit bias, normalization, embeddings, heads, and elementwise terms. The table describes available structure before training, not which folds actually fire after weights are chosen.}
\label{tab:dictionary}
\begin{center}

\small
\begin{tabularx}{\textwidth}{@{}>{\raggedright\arraybackslash}p{0.12\textwidth}>{\raggedright\arraybackslash}p{0.20\textwidth}>{\raggedright\arraybackslash}p{0.20\textwidth}>{\raggedright\arraybackslash}p{0.20\textwidth}>{\raggedright\arraybackslash}X@{}}
\toprule
module & align / exposed pattern & possible fold & structural contribution & leading graph cost \\
\midrule
convolutional stage & $Q_{\rm local}$: translated patches; $F_W$ produces shared responses & $F_W$: kernel directions collapsed on the reachable domain & Direction choice $g\,B(k_hk_wc_i/g,c_o/g)$ once per layer; the ways of cutting counted at the cut that follows & $\operatorname{Par}=k_hk_wc_ic_o/g$; MAC $=\operatorname{Par}HW$ \\
ReLU & preceding affine map places a crease & binary selection from $\{0,x\}$ & a cut: $\log_2\nu(N,$\allowbreak$d_{\rm new})\le N$ per counted map; no support-span increase & one comparison per activation \\
GELU / SiLU / sigmoid & preceding scalar responses & smoothed binary selection & a cut, as ReLU; no support-span increase & elementwise scalar nonlinearity \\
mean/max pool & aligns a spatial window & locations and within-window configurations & span increase; $0$ within one map; average pooling's lost directions are deducted at the cut that counts them & linear in window visits \\
self-attention & pairwise controller and values on token supports & token configurations with equal weighted aggregates & $q,k,v$: $B(d,d_h)$ per head each; scores and aggregation $0$; span of combined input supports; pre-softmax rank $\le\sum_r\min(d,d_h)$ & $4nd^2+2n^2d$ MACs \\
FFN / MLP layer & pointwise FFN or dense mixing of input coordinates & affine kernel and activation & $B(d,d_{\rm ff})+B(d_{\rm ff},d)$, the activation a cut; FFN inherits span; dense input mixing may span the field; order $+1$ & $2ndd_{\rm ff}$ for transformer FFN \\
normaliza\-tion & shared centred coordinates & LN core: additive-shift fibers for $\epsilon>0$; affine gains may add collisions. Softmax: additive-shift fibers & see domain conditions below & linear in vector size \\
concat. / add & shared output coordinates & concat.\ is injective; add removes $(t,-t)$ & $0$; $r$ branches concatenated at a cell's output combine by the wedge product, $rL_{\rm int}-\log_2r!$ for a cell of interior $L_{\rm int}$ & linear in output size \\
residual block & skip and branch share coordinates & conditional; injective under \cref{app:preservation} & the add contributes $0$; a two-endpoint max is $b+\operatorname{ReLU}(a-b)$, one cut & branch cost plus merge \\
\bottomrule
\end{tabularx}
\end{center}
\end{table*}
\FloatBarrier

\Cref{tab:lookup} gives the count of each primitive; the paragraph that
follows it states what the definition implies where primitives interact.
Notation: $n$ output sites or tokens; $c_i,c_o$
input/output maps; $g$ groups; $k$ kernel width; $H'W'$ retained output grid;
$s$ accumulated stride; $m$ independent branches merged; $d,d_{\rm ff}$
transformer widths; $V$ vocabulary size; $N$ positions of a cut's map;
$d_{\rm new}$ coefficients first reaching the cut; $k_{\rm in}$ inputs read by
each kernel feeding the cut; $k_p,s_p$ pool window and stride; $n_{\rm cls}$
classes; ``span'' is the support span, the input sites a response depends on.

\clearpage
\begingroup
\small
\setlength{\tabcolsep}{3pt}
\renewcommand{\arraystretch}{1.27}
\begin{longtable}{@{}>{\raggedright\arraybackslash}p{0.22\textwidth}>{\raggedright\arraybackslash}p{0.092\textwidth}>{\raggedright\arraybackslash}p{0.19\textwidth}>{\raggedright\arraybackslash}p{0.12\textwidth}>{\raggedright\arraybackslash}p{0.13\textwidth}>{\raggedright\arraybackslash}p{0.17\textwidth}@{}}
\caption{Ledger lookup table.}\label{tab:lookup}\\
\toprule
primitive & role & $L$ & Par & MAC & span / $\Dalg$ \\
\midrule
\endfirsthead
\multicolumn{6}{l}{\textit{Table \thetable: Ledger lookup table (continued).}}\\
\toprule
primitive & role & $L$ & Par & MAC & span / $\Dalg$ \\
\midrule
\endhead
\midrule
\multicolumn{6}{r}{\textit{Continued on next page.}}\\
\endfoot
\bottomrule
\endlastfoot
input site; gather; patch extraction; concat & align & $0$ & $0$ & $0$ & span $+$ support; $\Dalg$ $+0$ (routing) \\
conv $k\times k$, $c_i\to c_o$, groups $g$ & fold & $gB(k^2c_i/g,c_o/g)$ per layer & $k^2c_ic_o/g$ & $\operatorname{Par}\cdot H'W'$ & span $+(k-1)s$; $\Dalg$ $+1$ \\
$1\times1$ conv & fold & $gB(c_i/g,c_o/g)$ per layer & $c_ic_o/g$ & $\operatorname{Par}\cdot H'W'$ & span $+0$; $\Dalg$ $+1$ \\
depthwise conv & fold & $c_i\log_2k^2$ per layer ($g=c_i=c_o$) & $k^2c_o$ & $\operatorname{Par}\cdot H'W'$ & span $+(k-1)s$; $\Dalg$ $+1$ \\
dense $d_i\to d_o$ & fold & $B(d_i,d_o)$ per layer & $d_id_o$ & $nd_id_o$ & span $=$ field; $\Dalg$ $+1$ \\
ReLU & fold (cut) & $\min(c,k_{\rm in})\cdot{}$ $\log_2\nu(N,$\allowbreak$d_{\rm new})$ & $0$ & $0$ & $\Dalg$ $+0$ \\
max / min over $m$ branches & fold (cut) & $m-1$ cuts, $\max(a,b)=b+\operatorname{ReLU}(a-b)$ & $0$ & $0$ & $\Dalg$ by this form \\
ordinary spatial max pool, window $k_p\times k_p$, stride $s_p$ & --- & $0$ (within one map; no winner index) & $0$ & $0$ & span $+(k_p-1)s$; grid $/s_p^2$; as max \\
average pool, window $k_p\times k_p$, stride $s_p$ & --- & $0$; lost directions deducted at the cut that counts them & $0$ & $0$ (pool work recorded separately) & span $+(k_p-1)s$; grid $/s_p^2$; $\Dalg$ $+1$ \\
spatial skip / stride $s'$ & fold & $0$ & $0$ & $0$; downstream MACs charged on retained grid only & grid $/s'^2$; $s\leftarrow ss'$ \\
GELU / SiLU / sigmoid & fold (cut) & as ReLU & $0$ & $0$ & $\Dalg$ $+0$ \\
pairwise scores $q_i\!\cdot\!k_j$ & --- & $0$ (combine positions within a map) & $0$ & $n^2d$ & span $=$ token field; $\Dalg$ $+0$ \\
softmax; value aggregation & --- & $0$ (reweights within each map) & $0$ & $n^2d$ & --- \\
$q,k,v,$ out projections & fold & $B(d,d_h)$ per head for $q,k,v$; $B(hd_h,d)$ out & $d^2$ each & $nd^2$ each & $\Dalg$ $+2$ \\
FFN $d\to d_{\rm ff}\to d$ & fold & $B(d,d_{\rm ff})$, then $B(d_{\rm ff},d)$ & $2dd_{\rm ff}$ & $2ndd_{\rm ff}$ & $\Dalg$ $+2$ \\
residual add, $m$ branches & --- & $0$ & $0$ & $0$ & $\Dalg$ $+0$; direct $+1$ \\
node sum of $k$ incoming edges & --- & $0$ & $0$ & $0$ & $\Dalg$ $+0$ \\
product merge $a\odot b$ (gating) & --- & $0$ & $0$ & $n d$ & $\Dalg$ $+0$ \\
$Q_{\rm ssm}$ (prefix scan) & align & $0$ & per scan parameterization & per scan (\cref{app:experiments}) & span $=$ prefix \\
BatchNorm / LayerNorm / RMSNorm & --- & $0$ & $0$ (excluded) & $0$ & $\Dalg$ $+0$ \\
cls token; positional embedding; rotary position & align & $0$ & $0$ (excluded) & $0$ & --- \\
token embedding $V\to d$ & fold & $B(V,d)$ & $0$ (excluded) & $0$ & $\Dalg$ $+1$ \\
readout head $d\to n_{\rm cls}$ & readout & excluded & $d\,n_{\rm cls}$ & $d\,n_{\rm cls}$ per readout site & $\Dalg$ $+1$ \\
\end{longtable}
\endgroup
\FloatBarrier

\clearpage
\paragraph{Applying the count.}
Definition~\ref{def:capacity} counts each direction once within a construction. Its
consequences for the
situations that recur are the following.
\begin{itemize}\setlength{\itemsep}{2pt}
\item[(i)] \textbf{Positions within one map.} Spatial and kernel positions inside one map are instances of one
response rule: a kernel is counted once per layer, and a combination of
positions within one map, with the same weights for every channel, contributes
$0$.
\item[(ii)] \textbf{Repeated cuts.} A cut is counted once, and a coefficient once, at the first cut it
reaches; where the order is open, the smaller count is taken. Two ReLUs on the
same field, or on fields differing by a positive scale, are one cut; a ReLU
on a field that is already nonnegative is the identity and counts $0$.
\item[(iii)] \textbf{Disconnected operations.} An operation with no surviving path from the input exposes nothing and
contributes $0$ to $L$, Par, and MAC.
\item[(iv)] \textbf{Null edges.} An edge declared \texttt{none} carries nothing and is removed before counting.
\item[(v)] \textbf{Stem and readout.} Stem and readout are counted by the table; only the readout is excluded
from $L$.
\item[(vi)] \textbf{Repeated blocks.} A block applied $r$ times with shared weights chooses its kernels once,
so they count once in $L$ and in Par; its applications' cuts are counted under (ii). MAC and
$\Dalg$ count each application.
\item[(vii)] \textbf{Linear composition.} A composition of linear maps is linear, so learnable linear folds in
succession with no nonlinearity between them are one fold in $L$, when each
intermediate output feeds only the next fold.
\item[(viii)] \textbf{Reparameterization.} A function of parameters alone, or a monotone reparameterization of a
coefficient (softplus on a step size), is not an operation on the response
field and is not counted.
\item[(ix)] \textbf{Dictionary extensions.} A primitive not in the table is added by declaring its role and its
$L$ rule before any candidate is evaluated, never afterwards.
\end{itemize}

In the table, ``excluded'' marks a quantity that exists but is not counted:
Par under the cost convention of \cref{app:cost}, and $L$ for the readout,
which acts on exposed patterns under the declared readout family of
EP\ref{princ:pattern} rather than exposing new ones.

\paragraph{Dictionary domain conditions.}
For LayerNorm with $\epsilon>0$, the normalization core identifies exactly
common additive shifts. The full affine LayerNorm has the same fibers if all
gains are nonzero; zero gains can introduce further collisions (all-zero gains
give a constant map). At $\epsilon=0$, restrict to nonzero variance and include
positive rescaling in the identified relation.
For the standard bispectrum on a finite commutative group, all Fourier
coefficients being nonzero is a sufficient condition for orbit completeness;
no uniform completeness claim is made on the degenerate domain. The normalized
variant $B/\|B\|$ additionally requires $B\ne0$ and, under the same completeness
conditions, identifies positive input rescalings as well as group translations
\citep[Appendices D--E]{sanborn2023}. Other group domains and variants require
their own completeness conditions.

\paragraph{Worked examples.}
On a $32\times32$ grid ($N=1024$), each layer followed by the first ReLU its
coefficients reach:

\begin{center}
\small
\begin{tabular}{@{}lll@{}}
\toprule
layer & direction term & cut term \\
\midrule
$3\times3$, $16\to16$ & $\log_2\binom{144}{16}\simeq69.2$ & $16\log_2\nu(1024,144)\simeq9{,}538.7$ \\
$1\times1$, $16\to64$ & $B(16,64)=0$ & $16\log_2\nu(1024,16)\simeq1{,}865.3$ ($16$ of the $64$ maps count) \\
\bottomrule
\end{tabular}
\end{center}

\subsection{Canonical constructions}
\label{app:canonical}
We exhibit CNNs, transformers and MLPs as programs in the class by expressing
their internal operations in the declared primitives and wiring, with exact
deterministic input--output correspondence. These constructions need not be
unique or shortest.

\subsubsection{Transformer blocks}
\label{sec:vit}

Take a standard pre-norm block \citep{dosovitskiy2021} on $n$ tokens of width $d$ with $h$ heads of
dimension $d_h=d/h$ and feed-forward width $d_{\rm ff}$. Work at deterministic
inference, with normalization, softmax and the chosen activation admitted in the
dictionary. In the attention formulas below, $X$ is the normalized token field;
displayed projections omit biases, which are included by affine maps when used.

\emph{Patch embedding} first extracts and flattens every patch: retaining their
positions makes this a reversible align. The shared affine projection then
folds any distinctions in its kernel on the reachable domain; it need not lose
information. Position embeddings and class-token insertion use affine maps and
concatenation.

\emph{Layer normalization} removes common additive shifts. With $\epsilon>0$,
its normalization core has no positive-scale quotient; nonzero affine gains
preserve these fibers, while degenerate gains may add collisions. For
$\epsilon=0$, positive-scale invariance holds on the nonzero-variance domain.

\emph{Score formation} $S_r=XB_rX^\top$ with
$B_r=W_{q,r}W_{k,r}^\top/\sqrt{d_h}$ of rank at most $d_h$ exposes a pairwise relation among
tokens. It supplies the controller for the fold that follows rather than lying on
the path the values take.

\emph{Softmax} identifies logit vectors differing by a common shift,
$\operatorname{softmax}(z+c\mathbf 1)=\operatorname{softmax}(z)$, exactly, and is
again a fold on one nuisance direction.

\emph{Value aggregation} $Z_r=\operatorname{softmax}(S_r)XW_{V,r}$ folds
configurations with equal outputs across all query positions. The align retains
both scores and values until aggregation; head concatenation and the output
projection complete the attention branch.
Each token represents an input support; attention combines their supports,
which may together span the whole image. Patch grouping is an intermediate
realization of such a pattern, not a bound on its range.

\emph{Residual addition} recombines the branch with the retained input. The
\emph{feed-forward sublayer} uses two pointwise affine maps with an activation
between them. Both pre-norm branches use these same primitives and wiring, so
the internal graph itself is a $QF$ program, without requiring one $QF$ stage
per transformer block.

\paragraph{Exact realization.}
The composition realizes a pre-norm transformer block exactly, with the
parameter and MAC counts of \cref{app:costs}; the factorized coefficients
$B_r$ and $C_r=W_{V,r}W_{O,r}$ retain the standard implementation. These are
construction costs, not lower bounds over all equivalent programs.

\subsubsection{Convolutional stacks}
\label{sec:cnn}

A convolutional stage is the worked example of \cref{eq:stage}: patch
extraction with declared placements is $Q_{\rm local}$; the subsequent $F_W$
performs kernel weighting and cross-channel linear aggregation, folding whatever
kernel directions it collapses; the activation folds response magnitudes; and
pooling folds site configurations. Local windows are chosen supports; their
composition can span the input. For unit-spaced one-dimensional stacks, including any local readout
in the count, connectivity gives the bound
\begin{equation}
\operatorname{span}(E)
\le\min\Bigl\{\operatorname{diam}(U),\ \sum_\ell d_\ell(k_\ell-1)\prod_{j<\ell}s_j\Bigr\}.
\label{eq:span}
\end{equation}
Costs are those of \cref{app:costs}, on the output grid actually
retained: a stride-$s$ stage is charged only for the $1/s^2$ of positions its
spatial-skip Fold keeps, so the ledger equals execution cost.

\subsubsection{The remaining families}

An unrestricted dense layer on flattened input exposes the full input span at
once, paying for all its connections. A deep MLP can still compose responses;
it does not prescribe local supports or spatial weight sharing. Residual wiring adds a bypass whose boundary
map may stay injective even when its branch folds (\cref{app:preservation}).
Group-equivariant and invariant layers enter as symmetry folds, with complete
invariants realizing the exact orbit quotient where an ordinary invariant would
identify more. The full exposure,
folding and cost dictionary is in \cref{tab:dictionary}.

\subsection{Experimental details}
\label{app:experiments}
Controlled studies test joint coverage, collision diagnosis, repair, and
training-budget predictions. Natural-image studies test the structural
distinctions of $L$, empirical screening, and bounded construction. Frozen
protocols and certificates are reported for the controlled and selection
studies (\cref{app:artifacts}); the structural intervention study below is
exploratory. An explicit
witness certifies joint coverage. A weight-independent cross-label
collision certifies impossibility. For unknown patterns, $\widehat C=2^L$ is the
architecture-based estimate of \cref{sec:estimate}, and its calibrated threshold is
tested against independently measured performance. Structural and learning
costs are reported separately.

\paragraph{Cost-exact controlled separation.}
For the binary \(T_{\rm far}\) task, we freeze two architectures with the same
explicit four-pair gather, shared \(2\to8\) affine encoder, ReLU, coordinatewise
max, and \(8\to1\) readout.  Architecture A gathers
\((0,4),(1,5),(2,6),(3,7)\), whereas B gathers
\((0,1),(2,3),(4,5),(6,7)\).  Thus the declared implementation has the same
\(\Dalg=3.31\) (the encoder, $1.31$ for the maximum over four inputs, and the readout), 24 non-bias parameters (33 trainable scalars including
affine biases), 72 MACs, width, and aggregation rule on both sides; only the
exposed supports differ.  The fixed gather is declared zero-parameter routing
and is not counted as a physical layer.

\begin{proposition}[Cost-exact \(T_{\rm far}\) separation]
\label{prop:tfar-separation}
Let \(y(x)\) be the OR of the four far-pair ANDs.  Under the frozen
implementation above, A realizes \(y\), while B cannot realize \(y\) for any
shared encoder parameters and any deterministic downstream readout.
\end{proposition}

\begin{proof}
The inputs \(x=(0,0,0,0,0,1,0,1)\) and
\(x'=(0,0,0,1,0,0,0,1)\) have labels \(0\) and \(1\), but both induce the
local-pair multiset \(\{(0,0),(0,0),(0,1),(0,1)\}\).  For every shared
encoder \(\phi_\theta:\{0,1\}^2\to\mathbb R^8\), coordinatewise max is a
function only of that multiset.  Hence
\(\pi_{f_{B,\theta}}\npreceq\pi_L\), so Proposition~\ref{prop:correct} and Theorem~\ref{thm:irreversible}
rule out every deterministic downstream readout.  For A, set one encoder coordinate to
\(\operatorname{ReLU}(a+b-1)\), set the other coordinates to zero, take the
maximum over the four far pairs, and read out that coordinate.  On binary
inputs this equals \(y\).  Enumeration of all \(2^8\) inputs is an independent
computational check of this analytic witness.
\end{proof}

The impossibility comes from the proof; training confirms it.

\paragraph{Training confirmation.}
Both architectures, and an unrestricted Tiny-MLP reading all eight inputs,
are trained on 128 of the 256 inputs for 4{,}000 Adam steps with three seeds
and evaluated on the full domain.  Far-Pair-QF reaches full-domain accuracy
$1.000$ in every seed; Local-QF reaches a mean of $0.745$ (range
$0.703$--$0.781$) and never reaches full accuracy, as the certificate requires;
Tiny-MLP reaches a mean of $0.987$.  The two models fall short of perfect
accuracy for different reasons: Local-QF carries a structural collision that no weights can remove,
whereas Tiny-MLP admits a task realization.  An expanded matrix of five seeds,
training sizes $\{64,128,192\}$, and five task--model pairs (75 trajectories),
together with a sixteen-initialization audit of Pair-QF, gives the same
separation at every scale.  On the companion $T_{\rm local}$ task the
pair-gather program coincides with the local-pair model, so their agreement
there is an identity rather than a test and serves only as a negative control.

\paragraph{Predeclared diagnosis and repair.}
Two further controlled families extend the same protocol; structural verdicts
were committed before training.  On an 81-input task, exhaustive enumeration
confirms a mixed-label collision for the all-ReLU variant, while the Keep and
Selective variants carry explicit witnesses that reach $100\%$.  On a
collision diagnosed in a Drop variant, restoring the discarded coordinate
$x_0$ recovers $98.44\%\pm1.56\%$ over seeds, against about $88.9\%$ and
$89.1\%$ for Drop and Wide-Drop.  The repaired model removes the diagnosed obstruction.

\paragraph{Blind budget prediction.}
To test a budget prediction motivated by EP\ref{princ:cost}, a budget rule for training steps as a
function of input size was calibrated on 4-, 6-, and 8-input instances, and
predictions for held-out 10- and 12-input instances were frozen before those
runs.  For Pair-QF, all ten held-out runs reach full-domain accuracy within
the predicted budget.  For Tiny-MLP the extrapolated rule fails: three of five
seeds at ten inputs and five of five at twelve.  The rule extrapolates a budget, and its failure refutes the extrapolation,
not EP\ref{princ:cost}; EP\ref{princ:cost} is tested by the predeclared runs at
four times the extrapolated budget. The failure shows that the rule predicts the budget of the task-matched
architecture and underestimates that of the MLP, which must expose the same
patterns at greater width. The MLP ($n\to16\to16\to1$, ReLU) covers the task:
one first-layer unit $\mathrm{ReLU}(x_i+x_{i+n/2}-1)$ per far pair, their sum
in the second layer, and the readout threshold $1/2$ realize the label on all
$2^{10}$ and $2^{12}$ inputs, with margin $1/2$.

\paragraph{Settings of the budget tests.}
The training set is the whole domain $\{0,1\}^n$, so a step is one
full-batch update; success is full-domain accuracy $1.0$. The rule takes the
largest first-exact step over seeds at $n=8$ plus the largest adjacent
per-input slope times $n-8$, rounded up: $46+9.5(n-8)$ steps under Adam and
$38+7.5(n-8)$ under SGD for the MLP. The falsification runs use four times
these budgets (Adam 260 and 336, SGD 212 and 272 at $n=10$ and $12$),
declared before the runs together with the success floor $p_0=0.1$ over 30
seeds. Adam uses learning rate $0.02$; SGD uses learning rate $0.5$, chosen
on the 4-input task from $\{0.01,0.1,0.5\}$, momentum $0.9$, no weight decay.
Weights are i.i.d.\ $\mathcal N(0,0.25^2)$ with zero biases. Calibration and
the held-out predictions use seeds $11,29,47,71,89$; the falsification runs
use $1000+i$, $i=0,\dots,29$.

\paragraph{Exact-realization and cost-formula audit.}
We audit the translations used to place standard computation graphs in the
align--fold class without training either graph.  A separately frozen QF
implementation is compared with the reference graph in double-precision
evaluation over five nontrivial parameter draws and four continuous random
input batches per draw.  We use both a same-shape CIFAR ResNet-20 basic block
and a downsampling $16\to32$ block with its $1\times1$ projection shortcut.
The QF graph explicitly applies dense local patch alignment, kernel weighting
and cross-channel linear folding, batch normalization, ReLU, the residual
addition, and the final ReLU.  Across all comparisons, the largest forward
absolute error is $1.8\times10^{-14}$ and the largest relative
parameter-gradient error is $7.0\times10^{-14}$.  A forced zero-preactivation
tie test also agrees exactly at the ReLU boundary.

We make the same audit for a canonical pre-norm ViT block with $n=65$ tokens,
$d=192$, three heads and $d_{\rm ff}=768$.  Explicit token normalization,
$q/k/v$ projections, score formation, softmax, value aggregation, output
projection, both residual additions, and the exact erf GELU feed-forward path
are compared with the reference graph.  All forward, input-gradient, and
parameter-gradient errors are zero in the audit.

The corresponding shape formulas also agree with the implementations
(\cref{tab:audit}). Trainable counts include affine BatchNorm parameters; the
cost convention counts convolution weights for the ResNet blocks and
$4d^2+2dd_{\rm ff}$ parameters, $4nd^2+2n^2d+2ndd_{\rm ff}$ MACs for the ViT
block. The MAC convention excludes normalization, activation, softmax,
residual addition, and pooling.

\begin{table}[h]
\caption{Shape formulas against the implementations.}
\label{tab:audit}
\begin{center}
\small
\begin{tabular}{@{}lrrr@{}}
\toprule
block & trainable Par & cost-convention Par & MAC \\
\midrule
ResNet-20 basic, same shape & 4{,}672 & 4{,}608 & 294{,}912 \\
ResNet-20 basic, downsampling $16\to32$ & 14{,}528 & 14{,}336 & 917{,}504 \\
pre-norm ViT, $n=65$, $d=192$, $d_{\rm ff}=768$ & 444{,}864 & 442{,}368 & 30{,}376{,}320 \\
\bottomrule
\end{tabular}
\end{center}
\end{table}

\paragraph{Extending the dictionary to a state-space mixer.}
The mixer of the official 768-dimensional, 24-layer Mamba-130M is translated
operation by operation: a local causal align, a continuous SiLU fold, a
controller branch, one additional align $Q_{\rm ssm}$ under which position $t$
receives responses on the prefix $\{0,\ldots,t\}$, a per-position product
merge, and a linear fold.  No other primitive is needed.  The translation is
checked against the official \texttt{Mamba.forward} path in double precision
over five parameter draws and four input batches, using the repository's
CPU-compatible bridge and a source-faithful scan where CUDA kernels are
unavailable: the largest forward absolute error is $3.64\times10^{-11}$ and
the largest relative parameter-gradient error $1.40\times10^{-10}$, with
parameter and MAC counts matching exactly.  At sequence length $T=2048$ one
mixer carries $3{,}770{,}880$ parameters and $7.817$G reference MACs.  This
places an SSM mixer in the class and in the same ledger as convolution and
attention.

\paragraph{Reference capacity audit and calibration.}
Before training, we audit the ledger on reference architectures. For
CIFAR-ResNet18 with a $3\times3$, stride-one stem and no input max-pool, the
first completed full-span stage is the first block at $8\times8\times256$.
Counting the kernels of every convolution and the ways every cut can fall gives
$L_{\rm first\text{-}full}\simeq436{,}105.4$, and for the complete network
$L_{\rm final}\simeq512{,}644.9$.

Standard Patch4-ViT has $n=65$ tokens including the class token, embedding
width $d=192$, $h=3$ heads of width $d_h=64$, and FFN width $d_{\rm ff}=768$.
Each block contributes its projections, $3h\,B(d,d_h)$ for $q,k,v$
and $B(d_{\rm ff},d)$ for the second FFN layer, the others being
$0$, and its GELU cut, $\min(d,d_{\rm ff})=d$ maps of $n$ positions, saturated
at $n$ bits each since $d\ge n$. Hence
\[
L_{\rm block}=3h\,B(d,d_h)+B(d_{\rm ff},d)+nd
\simeq14{,}648.6,
\]
which is already full-span in block 1, and $L_{\rm final}\simeq175{,}783.8$
after 12 blocks. These reference values calibrate
capacity thresholds; a threshold is relative to a declared reference model.  For the ResNet-20 block family below, the threshold is read from the
early-thin, add, delete-S2 variant of \cref{tab:surgery}, with terminal
response width $k=64$.

\paragraph{Structural interventions on CIFAR-100.}
Seven predeclared variants of ResNet-20 are trained on CIFAR-100 for 100
epochs with three seeds (\cref{tab:surgery}). Deleting or narrowing blocks
reduces accuracy in every case. At equal parameters and MACs, the max merge,
written $b+\operatorname{ReLU}(a-b)$, carries one bit per channel more than the
additive merge where the shortcut is a projection, $112$ bits in both
variants; on an identity shortcut $\max(a,x)\ge x\ge0$, so the ReLU after the
merge is the identity and counts $0$. It scores $1.43$ and $0.28$ points lower: a difference this small in $L$
does not order accuracy. Moved-ReLU, which drops the ReLU after each
merge and puts one on the shortcut, has a smaller ledger than the standard
model ($97{,}415$ against $136{,}693$, still above the threshold) and lands
within noise of it.

\begin{table}[t]
\caption{ResNet-20 structural variants on CIFAR-100, mean of three seeds,
100 epochs. Parameters are total trainable; $L$ on the retained grid. Same
recipe and seeds as \cref{tab:tasks}, separate implementation.}
\label{tab:surgery}
\begin{center}
\small
\begin{tabular}{@{}lrrr@{}}
\toprule
Variant & Par & $L$ & Acc.\ (\%) \\
\midrule
Standard ResNet-20 & 278{,}324 & 136{,}693 & 69.06 \\
Moved-ReLU & 278{,}324 & 97{,}415 & 68.88 \\
Early-thin, add, keep S2 & 268{,}412 & 121{,}379 & 68.79 \\
Early-thin, max, keep S2 & 268{,}412 & 121{,}491 & 67.36 \\
Early-thin, add, delete S2 & 231{,}292 & 88{,}047 & 66.94 \\
Early-thin, max, delete S2 & 231{,}292 & 88{,}159 & 66.66 \\
Half-width, max & 144{,}356 & 92{,}421 & 64.05 \\
\bottomrule
\end{tabular}
\end{center}
\end{table}

\paragraph{Bounded selection within a frozen family.}
Two frozen enumerations exercise Proposition~\ref{thm:selection} with no candidate
training. A network-level enumeration of ResNet-20 stage widths and block
counts ($72$ candidates) returns two front points on
$(\operatorname{Par},\operatorname{MAC},\Dalg)$: width and depth move
parameters and MACs together. The block-level enumeration varies the layer
multiset within $\pm1$ of the standard block, $3\times3$ versus $1\times1$
kernels, and layer order, with stage widths fixed. Of $140$ legal schemas,
$39$ pass $L\ge88{,}047$ with parameter and MAC bounds and terminal width
$k=64$; $10$ are cost-nondominated with the registry's MACs (\cref{app:artifacts}) and $5$ with executed MACs, on four and two numeric ledgers. Six
representatives spanning both kernel orders and zero to two ReLUs before the
merge, the standard block, and eight further schemas were trained with three
seeds (\cref{tab:a5}). The seven admitted schemas are the seven most
accurate, and the seven excluded are exactly those with no nonlinearity
between their two convolutions. The standard block's width narrowed to the
same parameters gives $64.3\%$ and $65.5\%$ at widths $11$ and $12$, with
$L$ below the threshold at width $11$ ($85{,}098$) and above it at width $12$
($95{,}004$).

\begin{table}[t]
\caption{The six ledger representatives on CIFAR-100, three seeds.
MAC$_{\rm exec}$ charges retained positions only; $L$ on the retained grid
with consecutive linear folds composed. Threshold $88{,}047$.}
\label{tab:a5}
\begin{center}
\small
\setlength{\tabcolsep}{4pt}
\begin{tabular}{@{}lcrrrr@{}}
\toprule
kernel order & ReLU between convs & Par & MAC$_{\rm exec}$ & $L$ & accuracy (\%) \\
\midrule
$3\times3\to1\times1$ & no & 147{,}632 & 21{,}944{,}576 & 69{,}725 & $62.53\pm0.30$ \\
$3\times3\to1\times1$ & yes & 147{,}632 & 21{,}944{,}576 & 101{,}952 & $66.43\pm0.19$ \\
$3\times3\to1\times1$ & yes, and before merge & 147{,}632 & 21{,}944{,}576 & 107{,}446 & $65.03\pm0.09$ \\
$1\times1\to3\times3$ & no & 168{,}112 & 24{,}041{,}728 & 69{,}725 & $62.65\pm0.38$ \\
$1\times1\to3\times3$ & yes & 168{,}112 & 24{,}041{,}728 & 95{,}720 & $65.80\pm0.37$ \\
$1\times1\to3\times3$ & yes, and before merge & 168{,}112 & 24{,}041{,}728 & 102{,}459 & $65.21\pm0.30$ \\
\bottomrule
\end{tabular}
\end{center}
\end{table}

\paragraph{All admissible blocks.}
\label{app:a5all}
The remaining admissible schemas were trained with the same recipe and
seeds, so every one of the $39$ has three seeds on CIFAR-100
(\cref{tab:a5all}).

\par\smallskip\noindent\emph{Capacity.} All clear the threshold, and their $L$ takes eight
values, from $88{,}995$ to $143{,}432$. Among the double $3\times3$ blocks, the
lowest two values belong to the six with no nonlinearity between the two
convolutions, which compose into one $5\times5$ fold; they score $64.24$--$65.62\%$, below the five such pairs
with one ($67.59$--$68.87\%$).

\par\smallskip\noindent\emph{Depth.} Blocks three convolutions deep average $1.0$--$1.5$ points below
two-convolution blocks with fewer parameters, although the group ranges
overlap, and the four lowest ($62.7$--$63.2\%$) reach the accuracy range of
the excluded blocks although they are above the threshold, consistent with
depth as a cost (EP2).

\par\smallskip\noindent\emph{Placement.} Within a group of
equal cost and equal $L$, placement of the ReLU and batch normalization moves
accuracy by up to $2.0$ points; six pairs differing only in batch-normalization position,
identical at inference in function class, Par, MAC, $\Dalg$, and $L$, differ by $0.01$--$0.82$ points.

\par\smallskip\noindent\emph{Cost.} The
best admissible block other than the standard one, a double $3\times3$ at
the standard block's cost, scores $68.40\%$ against the standard block's
$68.87\%$. Among the $28$ admissible blocks cheaper than the standard one,
the ledger's block ($147{,}632$ parameters, one ReLU) has the highest mean,
$66.43\%$.

\begin{table}[h]
\caption{All $39$ admissible block schemas on CIFAR-100, three seeds each,
grouped by depth and parameters.}
\label{tab:a5all}
\begin{center}
\small
\begin{tabular}{@{}cclccc@{}}
\toprule
$\Dalg$ & Par & structure & schemas & range (\%) & mean (\%) \\
\midrule
$16.5$ & $276{,}656$ & two $3\times3$ & $11$ & $64.24$--$68.87$ & $66.40$ \\
$16.5$ & $168{,}112$ & $1\times1$ and $3\times3$ & $5$ & $64.90$--$65.80$ & $65.34$ \\
$16.5$ & $147{,}632$ & $3\times3$ and $1\times1$ & $5$ & $64.08$--$66.43$ & $65.21$ \\
$21$ & $163{,}760$ & $3\times3$ and two $1\times1$ & $6$ & $63.89$--$64.74$ & $64.17$ \\
$21$ & $184{,}240$ & two $1\times1$ and a $3\times3$ & $12$ & $62.72$--$65.15$ & $63.83$ \\
\bottomrule
\end{tabular}
\end{center}
\end{table}

\paragraph{Small-space construction audit.}
On the pair-gather family, all $32$ declared candidates are enumerated with
the budgeted procedure ($49$ prefixes expanded, $112$ generated, $32$
completed), returning a four-point Pareto front with no candidate training
and no incorrect pruning.

\subsection{Post-training pruning on the same model}
\label{app:pruning}
\begin{table}[H]
\caption{ResNet-20 on CIFAR-100: post-training filter pruning (Table 5 of
\citealp{zhang2023lfp}; each method's own baseline 68.47, 278.3k parameters,
41.20M FLOPs, 300 epochs of fine-tuning for LFP) against the best-performing member of the ledger's preselected set
(our baseline $68.9\pm0.4$, 276,656 parameters, 40.8M MACs, 100 epochs
from scratch, 3 seeds).}
\label{tab:pruning}
\begin{center}
\small
\begin{tabular}{@{}lccc@{}}
\toprule
method & parameters $\downarrow$ & FLOPs $\downarrow$ & $\Delta$ top-1 \\
\midrule
L1-norm & 36.7\% & 49.5\% & $-1.88$ \\
FPGM-0.4 & 34.0\% & 50.0\% & $-1.79$ \\
LFP & 36.7\% & 50.0\% & $-1.04$ \\
IENP & 39.4\% & 51.5\% & $-2.71$ \\
LFP & 43.4\% & 52.3\% & $-2.65$ \\
\midrule
ledger pick, $3\times3\to1\times1$, one ReLU (best of the preselected set) & 46.6\% & 46.2\% & $-2.44$ \\
\bottomrule
\end{tabular}
\end{center}
\end{table}

\subsection{Related work in detail}
\label{app:related}

\paragraph{Unified accounts of architectures.}
Geometric deep learning \citep{bronstein2021} organizes architectures by the
symmetries they respect; categorical deep learning
\citep{gavranovic2024categorical} gives an algebraic language, monads valued
in parametric maps, that recovers both such constraints and implementations.
MetaFormer \citep{yu2022metaformer} abstracts transformers and MLP-like
models into one template with an interchangeable token mixer, and
structured state space duality \citep{dao2024ssd} shows that a class of
state-space models and a class of masked attention compute the same maps.
The align--fold class shares their aim of one description for many
families. It differs in what the description is for: it carries a ledger of
pattern constructions and cost, computed before training and used to
diagnose coverage and to select within a declared family.

\paragraph{Training-free selection.}
Zero-cost proxies score initialized networks: NASWOT by activation patterns
\citep{mellor2021naswot}, SynFlow by synaptic saliency
\citep{tanaka2020synflow}, Zen by an expressivity score \citep{lin2021zen},
and TE-NAS by the conditioning of the neural tangent kernel together with
the number of linear regions \citep{chen2021tenas}. NASGraph
\citep{huang2024nasgraph} converts an architecture to a graph and ranks it by
graph measures such as average degree, without data and on a CPU. These
methods rank candidates. Our framework places the candidates in one class,
certifies structural obstructions, and reads its ledger directly from the
architecture, without instantiating or training a network; it uses $L$ to
order candidates and, as an admissibility threshold, together with a
cost-Pareto front. The closest quantities are linear-region counts \citep{montufar2014}
and the regions measured by TE-NAS. Both concern partitions of input space.
The ledger counts formal basis transformations of a structure. A related geometric interpretation of hidden layers as folding
operators appears in \citet{montufar2014}, whereas folding in our framework
is a general primitive across architectural families.

\paragraph{Analyses of trained networks.}
Layer-wise studies of trained models, such as the stages of inference in
large language models \citep{lad2025remarkable}, describe what a network
computes after training. Our framework works before training, reading its
ledger from the architecture alone.

\subsection{Additional results}

\paragraph{EP1 on a complete domain.}
\label{app:p1enum}
Grammars (declared before tasks): single pixels; adjacent-pair AND, OR, XOR;
all-pair AND, OR, XOR; $2\times2$ window counts, AND, OR; row and column
counts, AND, OR; the whole image as one pattern. Tasks: a full row; equal
opposite corners; majority; parity; left--right symmetry; XOR of two
corners; and, held out until the grammars were fixed, all four corners
equal. Collisions are found by exact integer grouping. Feasible cells carry
an LP solution scaled to integers and checked on all $512$ inputs;
infeasible cells carry an integer Farkas witness. Adjacent pairs lose
exactly one pair of $130{,}816$, the two complementary checkerboards. Parity
under all pairs has no witness of size $\le3$; weighting each Hamming level
by $(84,28,7,1)$, the third finite difference, gives two multisets of $336$
images with equal sums of every pairwise feature, since each such sum is
quadratic in the number of ones and parity is not.

\paragraph{Without position embedding.}
\label{app:nope}
\begin{table}[h]
\caption{Published results without position embedding, read through the
fiber criterion. The criterion concerns what the architecture exposes; the
reported numbers are the authors'.}
\label{tab:nope}
\small

\begin{center}
\begin{tabular}{@{}p{0.23\textwidth}p{0.3\textwidth}p{0.37\textwidth}@{}}
\toprule
setting & what exposes order & result \\
\midrule
ViT-B/16, ImageNet 5-shot \citep{dosovitskiy2021} & position embedding & $61.4$ without vs $64.2$ with \\
causal LM \citep{haviv2022nopos} & causal mask: position $t$ sees $\{1,\ldots,t\}$ & perplexity $13.10$ without vs $13.05$ with \\
bidirectional MLM \citep{haviv2022nopos} & nothing & perplexity $147.2$ without vs $4.1$ with \\
jigsaw, this paper & nothing (ViT, no PE) & chance, certified before training \\
\bottomrule
\end{tabular}
\end{center}
\end{table}
Classification keeps much of its accuracy without position embedding because
the retained responses still carry most of what the labels need; this is a
reading of the published result, not a fiber certificate. The causal mask as
an order-exposing mechanism is analysed in \citet{kazemnejad2023nope}.

\paragraph{ViT-Lite.}
\Cref{tab:vit} gives all 24 configurations, including the five in \cref{fig:gate}b.
Configurations of equal depth and width differ only in the MLP ratio; among
them the one with the larger $L$ is the more accurate in 21 of 24 pairs, and
the other three differ by at most $0.10$ points.
\begin{table}[h]
\caption{ViT-Lite on CIFAR-10, all 24 configurations (patch 4), three seeds;
$L$ in thousands of bits; ratio is $L$ over the threshold $L$(ViT-Lite-6/4).}
\label{tab:vit}
\begin{center}
\small
\begin{tabular}{@{}rrrrrrrl@{}}
\toprule
depth & width & MLP ratio & $L$ (k) & ratio & Par (M) & accuracy (\%) & note \\
\midrule
7 & 256 & 3 & 138.5 & 1.178 & 4.60 & $93.36\pm0.45$ & over cost bound \\
7 & 256 & 2 & 137.1 & 1.167 & 3.68 & $93.30\pm0.09$ & ViT-Lite-7/4, cost bound \\
7 & 256 & 1 & 133.6 & 1.136 & 2.77 & $92.80\pm0.11$ & front, with 6/4 \\
6 & 256 & 3 & 118.7 & 1.010 & 3.95 & $92.79\pm0.26$ & over cost bound \\
6 & 256 & 2 & 117.5 & 1.000 & 3.16 & $92.80\pm0.27$ & ViT-Lite-6/4, threshold \\
\midrule
6 & 256 & 1 & 114.5 & 0.974 & 2.37 & $92.13\pm0.25$ &  \\
7 & 192 & 3 & 101.9 & 0.867 & 2.59 & $92.54\pm0.22$ &  \\
7 & 192 & 2 & 100.9 & 0.858 & 2.08 & $92.47\pm0.23$ &  \\
5 & 256 & 3 & 98.9 & 0.842 & 3.29 & $92.40\pm0.13$ &  \\
7 & 192 & 1 & 98.2 & 0.836 & 1.56 & $91.60\pm0.26$ &  \\
5 & 256 & 2 & 97.9 & 0.833 & 2.64 & $91.89\pm0.20$ &  \\
5 & 256 & 1 & 95.4 & 0.812 & 1.98 & $91.22\pm0.20$ &  \\
6 & 192 & 3 & 87.3 & 0.743 & 2.22 & $91.99\pm0.13$ &  \\
6 & 192 & 2 & 86.5 & 0.736 & 1.78 & $91.80\pm0.24$ &  \\
6 & 192 & 1 & 84.2 & 0.716 & 1.34 & $90.98\pm0.04$ &  \\
4 & 256 & 3 & 79.1 & 0.673 & 2.64 & $90.83\pm0.16$ &  \\
4 & 256 & 2 & 78.4 & 0.667 & 2.11 & $90.85\pm0.54$ &  \\
4 & 256 & 1 & 76.3 & 0.649 & 1.59 & $89.71\pm0.38$ &  \\
5 & 192 & 3 & 72.8 & 0.619 & 1.85 & $90.77\pm0.48$ &  \\
5 & 192 & 2 & 72.0 & 0.613 & 1.49 & $90.87\pm0.31$ &  \\
5 & 192 & 1 & 70.2 & 0.597 & 1.12 & $89.85\pm0.42$ &  \\
4 & 192 & 3 & 58.2 & 0.495 & 1.49 & $89.22\pm0.13$ &  \\
4 & 192 & 2 & 57.6 & 0.490 & 1.19 & $88.93\pm0.62$ &  \\
4 & 192 & 1 & 56.1 & 0.477 & 0.90 & $87.78\pm0.55$ &  \\
\bottomrule
\end{tabular}
\end{center}
\end{table}

\paragraph{Language model: depth as a cost.}
\label{app:lm}
Decoder-only models on TinyStories \citep{eldan2023tinystories}, a $21$\,M reference. The family contains $891$ candidates under the same
ledger; the reported configurations were trained with two seeds under the
same token budget.

\begin{table}[h]
\small

\begin{center}
\begin{tabular}{@{}lrrr@{}}
\toprule
configuration & Par / ref & $\Dalg$ / ref & val.\ loss $-$ ref (nats) \\
\midrule
16 layers, width 416 & 0.78 & 1.32 & $+0.05$ \\
24 layers, width 256 & 0.59 & 1.95 & $+0.19$ \\
48 layers, width 160 & 0.35 & 3.84 & $+0.41$ \\
64 layers, width 128 & 0.30 & 5.11 & $+0.50$ \\
\bottomrule
\end{tabular}
\end{center}
\end{table}

A shared block's kernels count once while each of its applications is a cut
of its own (\cref{app:dictionary}, (vi)), so sharing adds capacity without
parameters; at matched MACs and depth a shared-weight model trails its
unshared twin by $0.12$ nats. The
prediction registered for the 24-layer point ($+0.05$) did not hold. Capped
at the reference's depth, the cheapest admissible configuration has six
blocks of width $416$, each applied twice, at $0.29$ of the reference's
parameters; it was not trained.

\paragraph{Tasks.}
The cross-task study uses MNIST \citep{lecun1998}, Fashion-MNIST
\citep{xiao2017fashion}, SVHN \citep{netzer2011svhn}, and CIFAR-10, CIFAR-100,
and its twenty superclasses \citep{krizhevsky2009learning}, all at
$32\times32$ with the CIFAR-100 recipe; horizontal flips are off for the two
digit tasks. On CIFAR-10 the three $3\times3\to1\times1$ blocks keep their
CIFAR-100 order: one ReLU $91.21$, two ReLUs $90.47$, no ReLU (excluded)
$88.58$, against $92.35$ for the standard block.

\paragraph{MobileLLM depth--width grids.}
\citet{liu2024mobilellm} train nine $125$\,M and ten $350$\,M configurations
of comparable size that trade depth for width. With the threshold read from each
group's baseline, the ledger's gate agrees with their training in the $125$\,M
group: every excluded configuration scores below every admitted one. In the
$350$\,M group one excluded configuration scores above the baseline; the
baseline is not that group's smallest success, and a threshold read from it
is a looser bound.

\paragraph{AutoFormer search spaces.}
Tiny space (ViT-Bench-101, $200$ subnets, each trained for $300$ epochs with
distillation on CIFAR-100, Flowers and Chaoyang): $180$ clear the threshold,
and the $20$ excluded are the subnets of width $192$ and depth $12$. The front
has four subnets: three of width $192$ at AutoFormer-T's depth $13$, Par
$1.05$--$1.06$ of its own, and one of width $216$ and depth $12$, Par $1.17$,
$\Dalg$ $0.93$; they score $76.45$--$77.56\%$ on CIFAR-100, $66.81$--$67.36\%$
on Flowers and $84.48$--$85.09\%$ on Chaoyang. Over the $200$, Spearman with
accuracy on the three datasets is $0.754$, $0.850$ and $0.429$ for $L$,
$0.637$, $0.854$ and $0.427$ for Par, and $0.683$, $0.854$ and $0.424$ for MAC.
On Chaoyang the $200$ accuracies have standard deviation $0.47$ points, $0.42$
among subnets of equal width and depth.

\par\smallskip\noindent\emph{Without distillation.} For $100$ of the subnets ($92$ admitted, $8$ excluded)
the benchmark also reports training without a teacher (\cref{tab:distill}).
On the same $100$ subnets the ordering by $L$ strengthens with distillation on
all three datasets. This is to some extent consistent with EP\ref{princ:cost}.

\begin{table}[h]
\caption{AutoFormer tiny space, the $100$ subnets trained both without and
with distillation: mean accuracy (\%) and Spearman correlation with accuracy.}
\label{tab:distill}
\begin{center}
\small
\begin{tabular}{@{}llrrrr@{}}
\toprule
dataset & distillation & accuracy & $L$ & Par & MAC \\
\midrule
CIFAR-100 & no & 68.82 & $-0.444$ & $-0.472$ & $-0.458$ \\
 & yes & 77.56 & $0.805$ & $0.721$ & $0.752$ \\
Flowers & no & 53.45 & $0.433$ & $0.448$ & $0.443$ \\
 & yes & 67.60 & $0.862$ & $0.848$ & $0.854$ \\
Chaoyang & no & 81.82 & $0.089$ & $0.075$ & $0.078$ \\
 & yes & 84.91 & $0.418$ & $0.444$ & $0.431$ \\
\bottomrule
\end{tabular}
\end{center}
\end{table}

\par\smallskip\noindent\emph{Inherited weights.} The same $200$ subnets also carry ImageNet top-1
accuracies measured with weights inherited from the released supernet, as
AutoFormer evaluates its own subnets. These fall into two clusters, $71$
subnets at $70.7$--$71.7\%$ and $129$ at $74.5$--$75.5\%$, which no single
choice of width, depth, heads or MLP ratio separates. Their Spearman
correlation is $-0.173$ with $L$, $-0.218$ with Par and $-0.203$ with MAC, and
$-0.04$, $-0.10$ and $-0.10$ with the subnets' own distilled accuracies on
CIFAR-100, Flowers and Chaoyang; the $180$ admitted average $73.82\%$, the
$20$ excluded $74.05\%$. Base space
(OoD-ViT-NAS, the $1{,}001$ subnets of the released file; inherited weights
only): all lie within $0.56$ points; Spearman with accuracy is $0.119$ for
$L$, $0.225$ for Par and $0.203$ for MAC; the mean is $82.02$
below $L(\text{AutoFormer-B})$ ($226$ subnets), $82.09$ between
$L(\text{AutoFormer-B})$ and $L(\text{DeiT-B})$ ($528$), $82.06$ above ($247$).
Only a network trained on its own finds the patterns that belong to it; the
patterns in a supernet's weights trace back to the original input through the
whole supernet, rather than to the input of the subnetwork.
This bears out EP\ref{princ:pattern}.

\paragraph{All 140 residual-block schemas.}
All 140 schemas are trained on CIFAR-100 and CIFAR-10, with admission read
from the ledger (\cref{tab:a5full}). Within the cost bound,
39 are admitted and 41 excluded. In every group of identical cost, every
admitted schema scores above every excluded one on both datasets (330 pairs).
The five admitted schemas at the lowest cost average $65.21\%$ and $90.64\%$. Across costs, the admitted average
$64.98\%$ and $90.18\%$, the excluded $60.50\%$ and $87.63\%$.

\begin{table}[h]
\caption{The 80 residual-block schemas within the cost bound, three seeds
each, grouped by identical Par, MAC and $\Dalg$: accuracy ranges (\%) of the
admitted (adm.) and excluded (exc.) schemas.}
\label{tab:a5full}
\begin{center}
\small
\begin{tabular}{@{}rrrrcccc@{}}
\toprule
& & \multicolumn{2}{c}{schemas} & \multicolumn{2}{c}{CIFAR-100} & \multicolumn{2}{c}{CIFAR-10} \\
Par & $\Dalg$ & adm. & exc. & adm. & exc. & adm. & exc. \\
\midrule
$131{,}504$ & 12 & 0 & 2 & --- & 63.58--63.65 & --- & 89.52--89.91 \\
$147{,}632$ & 16.5 & 5 & 6 & 64.08--66.43 & 61.98--63.22 & 90.40--91.21 & 88.45--89.02 \\
$163{,}760$ & 21 & 6 & 9 & 63.89--64.74 & 57.46--59.56 & 89.41--90.37 & 85.18--87.08 \\
$168{,}112$ & 16.5 & 5 & 6 & 64.90--65.80 & 62.36--63.67 & 89.98--90.37 & 88.92--89.27 \\
$184{,}240$ & 21 & 12 & 18 & 62.72--65.15 & 58.29--62.09 & 88.77--90.01 & 84.02--87.80 \\
$276{,}656$ & 16.5 & 11 & 0 & 64.24--68.87 & --- & 90.08--92.35 & --- \\
\bottomrule
\end{tabular}
\end{center}
\end{table}

\paragraph{NAS-Bench setting.}
\label{app:nas}
On NAS-Bench-201 \citep{dong2020nasbench201} and NAS-Bench-101
\citep{ying2019nasbench101} the threshold is the $L$ of a standard residual
block written as a cell ($L=251{,}414$ and $2{,}321{,}233$); the reference
cell was chosen before any accuracy was read. The cost bound is the reference's Par and MAC.
Accuracies are the benchmarks' own, averaged over their repeats (108 epochs
on NAS-Bench-101).

\begin{table}[h]
\caption{Spearman correlation with accuracy on the NAS-Bench spaces. Full
spaces: all $15{,}625$ and $423{,}624$ cells. Proxy samples: the
$2{,}000$-cell NAS-Bench-201 subsample on which every proxy was scored, and the
$400$-cell stratified NAS-Bench-101 sample (unweighted). TE-NAS is its
negated condition number.}
\label{tab:spearman}
\begin{center}
\small
\begin{tabular}{@{}llrrrr@{}}
\toprule
& & \multicolumn{3}{c}{NAS-Bench-201} & NAS-Bench-101 \\
\cmidrule(lr){3-5}\cmidrule(lr){6-6}
& measure & CIFAR-10 & CIFAR-100 & ImageNet16-120 & CIFAR-10 \\
\midrule
full space & $L$ & $\mathbf{0.846}$ & $\mathbf{0.831}$ & $\mathbf{0.812}$ & $\mathbf{0.684}$ \\
& Par & $0.822$ & $0.797$ & $0.776$ & $0.435$ \\
& MAC & $0.822$ & $0.797$ & $0.776$ & $0.434$ \\
& NASWOT & $0.760$ & $0.769$ & $0.770$ & --- \\
& SynFlow & $0.768$ & $0.759$ & $0.745$ & --- \\
\midrule
proxy samples & $L$ & $\mathbf{0.842}$ & $\mathbf{0.830}$ & $\mathbf{0.811}$ & $\mathbf{0.849}$ \\
& Par & $0.819$ & $0.795$ & $0.775$ & $0.537$ \\
& NASWOT & $0.740$ & $0.756$ & $0.755$ & $0.741$ \\
& SynFlow & $0.757$ & $0.753$ & $0.738$ & $0.573$ \\
& Zen & $0.708$ & $0.693$ & $0.699$ & $0.687$ \\
& ZiCo & $0.785$ & $0.789$ & $0.777$ & $0.842$ \\
& TE-NAS & $0.624$ & $0.628$ & $0.561$ & --- \\
\bottomrule
\end{tabular}
\end{center}
\end{table}

\begin{table}[!ht]
\caption{Spearman correlation with accuracy in the other trained families.
ViT-Lite: all $24$ configurations. Residual blocks: all $140$ schemas, and
the $14$ trained first, on which the proxies were scored. MACs of the residual
blocks are those of the block-schema registry, on the input grid (\cref{app:artifacts});
on the $14$ blocks there are only two cost classes, and this count orders them
opposite to parameters, hence the opposite signs. Bold: the largest in each row.}
\label{tab:spearmanfam}
\begin{center}
\small
\begin{tabular}{@{}lrrrrrrrr@{}}
\toprule
family / dataset & $n$ & $L$ & Par & MAC & NASWOT & SynFlow & ZiCo & Zen \\
\midrule
ViT-Lite / CIFAR-10 & $24$ & $\mathbf{0.969}$ & $0.841$ & $0.861$ & --- & --- & --- & --- \\
residual / CIFAR-100 & $140$ & $\mathbf{0.871}$ & $0.219$ & $0.258$ & --- & --- & --- & --- \\
residual / CIFAR-10 & $140$ & $\mathbf{0.851}$ & $0.278$ & $0.371$ & --- & --- & --- & --- \\
residual / CIFAR-100 & $14$ & $\mathbf{0.705}$ & $0.324$ & $-0.324$ & $0.613$ & $-0.108$ & $-0.099$ & $-0.367$ \\
residual / CIFAR-10 & $14$ & $\mathbf{0.835}$ & $0.000$ & $0.000$ & $0.799$ & $-0.015$ & $0.022$ & $-0.457$ \\
\bottomrule
\end{tabular}
\end{center}
\end{table}

\begin{table}[!ht]
\caption{Kendall's $\tau$ with accuracy in the $13$ comparisons of
\cref{tab:spearman,tab:spearmanfam}: $L$, the higher of Par and MAC, and the
highest training-free proxy where proxies were scored.}
\label{tab:kendall}
\begin{center}
\small
\begin{tabular}{@{}llrrl@{}}
\toprule
family & architectures / dataset & $L$ & cost & proxy \\
\midrule
NAS-Bench-201 & all cells / CIFAR-10 & $\mathbf{0.672}$ & $0.654$ & NASWOT $0.571$ \\
& all cells / CIFAR-100 & $\mathbf{0.655}$ & $0.627$ & NASWOT $0.578$ \\
& all cells / ImageNet16-120 & $\mathbf{0.641}$ & $0.607$ & NASWOT $0.582$ \\
& proxy sample / CIFAR-10 & $\mathbf{0.665}$ & $0.652$ & ZiCo $0.593$ \\
& proxy sample / CIFAR-100 & $\mathbf{0.653}$ & $0.627$ & ZiCo $0.596$ \\
& proxy sample / ImageNet16-120 & $\mathbf{0.640}$ & $0.608$ & ZiCo $0.585$ \\
NAS-Bench-101 & all cells / CIFAR-10 & $\mathbf{0.500}$ & $0.307$ & --- \\
& proxy sample / CIFAR-10 & $\mathbf{0.656}$ & $0.390$ & ZiCo $0.645$ \\
ViT-Lite & $24$ / CIFAR-10 & $\mathbf{0.875}$ & $0.701$ & --- \\
residual & $140$ / CIFAR-100 & $\mathbf{0.718}$ & $0.183$ & --- \\
& $140$ / CIFAR-10 & $\mathbf{0.699}$ & $0.257$ & --- \\
& $14$ / CIFAR-100 & $\mathbf{0.475}$ & $0.274$ & NASWOT $0.407$ \\
& $14$ / CIFAR-10 & $\mathbf{0.680}$ & $0.000$ & NASWOT $0.575$ \\
\bottomrule
\end{tabular}
\end{center}
\end{table}

\paragraph{Effect of propagating structural dependencies.}
\label{app:propagation}
\emph{The two estimates.} Without propagation, every cut contributes
$c_R\log_2\nu(N_R,d_R)$ whatever the cuts before it have switched off. With
propagation, a cut reads nothing at a position where every one of its sources
is off in all maps, and the constructions in which this happens are removed.
One position of one map is off in exactly half of the ways of cutting it,
since negating the kernel mirrors every way, and the maps of a source have
their own kernels. When each source is read at a single position, a given
position therefore collapses in a share $\prod_s2^{-c_s}$ of the constructions,
$c_s$ being the number of maps of source $s$; a source reached without a
nonlinearity is never off, and then nothing collapses. At one position, the
collapses of different cuts are combined as a union; positions are added, and
a construction with a collapse is removed whole, so the share removed is an
upper estimate. Sources read through larger windows collapse more rarely and
are not propagated. $L$ is the estimate without propagation plus
$\log_2(1-\text{share removed})$; in NAS-Bench-101 the deduction of a cell's
interior is taken once for each concatenated branch.

\emph{Size.} The largest deduction is $0.385$ bits on NAS-Bench-201, $0.075$
bits among the $140$ residual schemas ($34$ of them carry one), and
$2\times10^{-5}$ bits on NAS-Bench-101. The transformer families carry none:
their feed-forward cuts read a residual stream that is never off. The
standard ResNet-20 and the three threshold models carry none either.

\emph{Ranking.} \Cref{tab:propagation} compares the two estimates on the $13$
comparisons of \cref{tab:spearman,tab:spearmanfam}. Only NAS-Bench-201 moves.
It has $303$ distinct values of $L$ among its $15{,}625$ cells without
propagation and $373$ with it: the deduction, which changes $L$ for $3{,}331$
cells, separates cells that were tied. In $51$ of the $62$ groups it
separates, the cells with the highest $L$ have a higher mean accuracy on
CIFAR-10 than those with the lowest ($40$ and $42$ groups on CIFAR-100 and
ImageNet16-120).
The residual schemas keep their $18$ distinct values and NAS-Bench-101 its
$3{,}387$.

\emph{Thresholds and admission.} The thresholds ($251{,}414$, $2{,}321{,}233$
and $88{,}047$ bits), the cells and schemas above them, the admitted and
excluded sets within each cost bound and their accuracies are the same under
both estimates.

\emph{Cost.} Both estimates are read from the same traversal of the
architecture, and propagation adds no measurable computation.

\begin{table}[!ht]
\caption{Spearman's correlation and Kendall's $\tau$ of $L$ with accuracy,
without and with propagation.}
\label{tab:propagation}
\begin{center}
\small
\begin{tabular}{@{}llcccc@{}}
\toprule
& & \multicolumn{2}{c}{Spearman} & \multicolumn{2}{c}{Kendall} \\
family & architectures / dataset & without & with & without & with \\
\midrule
NAS-Bench-201 & all cells / CIFAR-10 & $0.8455$ & $0.8458$ & $0.6719$ & $0.6717$ \\
& all cells / CIFAR-100 & $0.8308$ & $0.8311$ & $0.6549$ & $0.6545$ \\
& all cells / ImageNet16-120 & $0.8119$ & $0.8123$ & $0.6414$ & $0.6413$ \\
& proxy sample / CIFAR-10 & $0.8411$ & $0.8415$ & $0.6653$ & $0.6654$ \\
& proxy sample / CIFAR-100 & $0.8293$ & $0.8297$ & $0.6534$ & $0.6534$ \\
& proxy sample / ImageNet16-120 & $0.8101$ & $0.8107$ & $0.6403$ & $0.6404$ \\
NAS-Bench-101 & all cells / CIFAR-10 & $0.6841$ & $0.6841$ & $0.5002$ & $0.5002$ \\
& proxy sample / CIFAR-10 & $0.8488$ & $0.8488$ & $0.6559$ & $0.6559$ \\
ViT-Lite & $24$ / CIFAR-10 & $0.9689$ & $0.9689$ & $0.8748$ & $0.8748$ \\
residual & $140$ / CIFAR-100 & $0.8714$ & $0.8714$ & $0.7184$ & $0.7184$ \\
& $140$ / CIFAR-10 & $0.8511$ & $0.8511$ & $0.6988$ & $0.6988$ \\
& $14$ / CIFAR-100 & $0.7050$ & $0.7050$ & $0.4748$ & $0.4748$ \\
& $14$ / CIFAR-10 & $0.8350$ & $0.8350$ & $0.6803$ & $0.6803$ \\
\bottomrule
\end{tabular}
\end{center}
\end{table}

\paragraph{Safe zone on NAS-Bench-201.}
Every one of the $2{,}140$ cells above the threshold reaches at least
$87.10\%$ on CIFAR-10, with median $93.07\%$.

\paragraph{Depth on NAS-Bench-101.}
Of the $329{,}494$ cells above the threshold, $25.9\%$ fall below $90\%$;
\cref{tab:depth101} groups them by quarters of $L$ and of algebraic depth. At
every level of $L$ the share rises with depth; over all of them it goes from
$9.7\%$ in the shallowest quarter to $59.2\%$ in the deepest, which holds
$57\%$ of these failures. In the highest quarter of $L$ it is $1.5\%$ for the
shallowest cells and $44.8\%$ for the deepest. Grouped by geometric depth,
the operations on the longest path through the cell, the projection of the
cell input not counted, it rises from $14.1\%$ to $35.9\%$. Among those of
equal $L$, the Spearman correlation between depth and accuracy, averaged over
the groups by their size, is $-0.57$ for the algebraic depth and $-0.17$ for
the geometric depth. Over the whole
space the Spearman correlation with accuracy is $0.684$ for $L$, $0.697$ for
$L$ with the geometric depth and $0.780$ for $L$ with the algebraic depth,
each pair combined by a linear fit of the two ranks. Fitted on four fifths of
the cells and scored on the remaining fifth, the values are $0.68$, $0.70$
and $0.78$, and $0.68$ with Par or MAC in place of the depth.

\begin{table}[h]
\caption{NAS-Bench-101, the cells above the threshold: share below $90\%$
(\%), by quarter of $L$ and quarter of algebraic depth. Last row: the same
cells by geometric depth, $1$--$2$, $3$, $4$ and $5$ operations on the
longest path through the cell.}
\label{tab:depth101}
\begin{center}
\small
\begin{tabular}{@{}lrrrr@{}}
\toprule
 & shallowest & & & deepest \\
\midrule
lowest quarter of $L$ & $30.5$ & $31.3$ & $44.4$ & $73.5$ \\
second & $10.6$ & $15.4$ & $24.1$ & $57.1$ \\
third & $6.9$ & $7.2$ & $12.0$ & $48.0$ \\
highest quarter of $L$ & $1.5$ & $1.5$ & $3.9$ & $44.8$ \\
\midrule
all cells above the threshold & $9.7$ & $13.0$ & $21.2$ & $59.2$ \\
\midrule
by geometric depth & $14.1$ & $16.5$ & $23.7$ & $35.9$ \\
\bottomrule
\end{tabular}
\end{center}
\end{table}

\paragraph{Admitted and excluded sets.}
Screening returns a set. \Cref{tab:sets} compares, within each family's cost
bound, the members the threshold admits with those it excludes. The admitted
average higher in every family whose members were trained individually, with
two exceptions within $0.10$ points: AutoFormer-T without distillation on
CIFAR-100 and Chaoyang. The
two rows measured with weights inherited from a supernet show no separation
($-0.23$ and $+0.06$ points).

\begin{table}[!ht]
\caption{Members admitted and excluded by the threshold within each family's
cost bound: counts and mean accuracy (\%). NAS-Bench-101: all cells within the cost bound, without subsampling.}
\label{tab:sets}
\begin{center}
\small
\begin{tabular}{@{}lrrrr@{}}
\toprule
family & admitted & excluded & mean, admitted & mean, excluded \\
\midrule
Residual blocks / CIFAR-100 & 39 & 41 & 64.98 & 60.50 \\
Residual blocks / CIFAR-10 & 39 & 41 & 90.18 & 87.63 \\
ViT-Lite / CIFAR-10 & 3 & 19 & 92.97 & 90.94 \\
AutoFormer-T / CIFAR-100, distilled & 180 & 20 & 77.57 & 75.74 \\
AutoFormer-T / Flowers, distilled & 180 & 20 & 67.98 & 66.50 \\
AutoFormer-T / Chaoyang, distilled & 180 & 20 & 84.69 & 84.32 \\
AutoFormer-T / CIFAR-100, no distillation & 92 & 8 & 68.81 & 68.91 \\
AutoFormer-T / Flowers, no distillation & 92 & 8 & 53.48 & 53.03 \\
AutoFormer-T / Chaoyang, no distillation & 92 & 8 & 81.82 & 81.84 \\
AutoFormer-T / ImageNet, inherited & 180 & 20 & 73.82 & 74.05 \\
AutoFormer-B / ImageNet, inherited & 775 & 226 & 82.08 & 82.02 \\
MobileLLM 125M & 6 & 3 & 44.43 & 42.87 \\
MobileLLM 350M & 7 & 3 & 49.24 & 48.27 \\
NAS-Bench-201 / CIFAR-10 & 260 & $12{,}104$ & 92.15 & 85.47 \\
NAS-Bench-201 / CIFAR-100 & 260 & $12{,}104$ & 67.79 & 59.30 \\
NAS-Bench-201 / ImageNet16-120 & 260 & $12{,}104$ & 38.60 & 31.45 \\
NAS-Bench-101 / CIFAR-10 & $269{,}024$ & $94{,}130$ & 90.58 & 86.17 \\
\bottomrule
\end{tabular}
\end{center}
\end{table}

\paragraph{Training-free proxies.}
On the controlled tasks of \cref{sec:coverage-exp}, SynFlow \citep{tanaka2020synflow} scores the
far and local architectures identically, and ZiCo \citep{li2023zico} ranks both Drop models above
the repaired one. On NAS-Bench-201, $L$ takes a few milliseconds per cell on
one CPU core and needs no seed; with a proxy's value at the reference cell as
its threshold, changing only the seed flips $64$, $19$, $4$ and $1$ of $300$ admission
decisions for NASWOT, ZiCo, SynFlow and Zen.

\subsection{External static accounting}
\label{app:external}
Published architecture pairs are re-expressed in the same ledger as a
consistency check of the accounting.  These are static re-computations of
others' reported results; they check that the ledger is well defined across
families.  For Swin-T \citep{liu2021swin}, shifted and unshifted
windows have identical parameters, MACs, elementwise work, peak field, and
$\Dalg$, while the original paper reports gains
of ImageNet $80.2\to81.3$, COCO box $47.7\to50.5$ and mask $41.5\to43.7$, and
ADE20K $43.3\to46.1$; the cyclic-shift latency reported there lies outside the
ledger by construction.  Vision Mamba \citep{zhu2024vim}, MambaOut
\citep{yu2024mambaout}, DeiT \citep{touvron2021deit}, VMamba
\citep{liu2024vmamba}, and ConvNeXt \citep{liu2022convnext} pairs from the
literature show that equal reported accuracy can be
reached with visibly different support mechanisms and resource ledgers, and in
particular that a global SSM support does not by itself yield higher accuracy.

\subsection{Registered artifacts}
\label{app:artifacts}
The reported controlled and construction studies identify the following
registry or certificate categories.
\begin{itemize}\setlength{\itemsep}{2pt}
\item \textbf{Controlled experiments.} The $T_{\rm far}$ iso-cost certificate
and training records; the expanded 75-run matrix and initialization audit; the
81-input and Drop/Wide-Drop registries and results; the blind-prediction file
and held-out results.
\item \textbf{Exact-realization certificates.} The ResNet block and ViT block
exactness certificates; the Mamba-130M official-path cross-check; the
enumeration of EP1 with its certificates; the jigsaw certificate and
declared-pattern readout.
\item \textbf{Capacity and cost audits.} The reference capacity audit; the
cross-layer ledger audit for the CIFAR-100 variants; the AutoFormer ledger
audits.
\item \textbf{Architecture selection.} The 72-candidate and 140-schema
enumeration ledgers with their frozen protocols and training selections; the
pair-gather construction audit; the ViT-Lite protocol; the language-model
selections.
\end{itemize}
The
block-schema registry records MACs as frozen, on the input grid; the
execution ledger of \cref{app:cost} is used elsewhere in this paper.

\end{document}